\documentclass[10pt,twocolumn,letterpaper]{article}
\PassOptionsToPackage{table}{xcolor}

\usepackage[pagenumbers]{cvpr} 

\newcommand{\resulttablestyle}{%
  \footnotesize
  \setlength{\tabcolsep}{1.25pt}%
  \renewcommand{\arraystretch}{1.15}}
\newcommand{\meanse}[3][]{%
  $#1{\pgfmathprintnumber[fixed,fixed zerofill,
    precision={\ifdim#2pt<10pt 2\else 1\fi}]{#2}}$\,%
  {\fontsize{6}{7}\selectfont\color{black!55}%
    $\pm\pgfmathprintnumber[fixed,fixed zerofill,
      precision={\ifdim#3pt<0.1pt 3\else 1\fi}]{#3}$}}

\newcommand{\modelname}[1]{\textit{#1}}

\definecolor{cvprblue}{rgb}{0.21,0.49,0.74}
\usepackage[pagebackref,breaklinks,colorlinks,allcolors=cvprblue]{hyperref}

\def\confName{CVPR}
\def\confYear{2027}

\usepackage{times}
\usepackage{helvet}
\usepackage{iftex}
\ifPDFTeX
  
\else
  \usepackage{fontspec}
\fi
\usepackage{graphicx}
\usepackage{float}
\usepackage{amsmath}
\usepackage{amssymb}
\usepackage{booktabs}
\usepackage{multirow}
\usepackage{xcolor}
\usepackage{url}
\usepackage{enumitem}
\usepackage{tikz}
\usepackage{pgfplots}
\usepackage{colortbl}
\usepackage{subcaption}
\usepackage{bbding}
\usepackage{multirow}
\usepackage{booktabs,tabularx,array,pifont}
\newcommand{\cmark}{\ding{51}}
\newcommand{\xmark}{\ding{55}}
\pgfplotsset{compat=1.18}
\usepgfplotslibrary{fillbetween}
\usetikzlibrary{shapes.geometric,arrows.meta,positioning,calc,fit,backgrounds,patterns,decorations.markings}

\usepackage{listings}

\lstdefinestyle{py}{
  language=Python,
  basicstyle=\fontfamily{lmtt}\fontsize{8.5}{9.5}\selectfont,
  keywordstyle=\bfseries\color{inputcolor},
  commentstyle=\itshape\color{gray!70!black},
  stringstyle=\color{phase1color!85!black},
  emph={add_schematic_symbol,get_pin_location,add_wire_path,add_label},
  emphstyle=\bfseries\color{inputcolor},
  backgroundcolor=\color{black!3},
  showstringspaces=false,
  keepspaces=true,
  tabsize=4,
  columns=fullflexible,
  frame=l,
  rulecolor=\color{phase1color},
  framerule=0.8pt,
  framesep=5pt,
  xleftmargin=6pt,
  xrightmargin=5pt,
  aboveskip=7pt,
  belowskip=7pt,
  breaklines=true,
  breakatwhitespace=true,
}

\newcommand{\numschemas}{2171}
\newcommand{\nummodels}{13}
\newcommand{\benchname}{\textup{\textsc{SCHetch}}}
\usepackage{xspace}
\newcommand{\kicad}{\textit{KiCad}\xspace}

\newcommand{\qinpeiEdit}[1]{\textcolor{black}{#1}}

\definecolor{phase1color}{HTML}{2A9D8F}
\definecolor{phase2color}{HTML}{E76F51}
\definecolor{inputcolor}{HTML}{264653}
\definecolor{outputcolor}{HTML}{E9C46A}
\definecolor{easycolor}{HTML}{4CAF50}
\definecolor{medcolor}{HTML}{FF9800}
\definecolor{hardcolor}{HTML}{F44336}

\title{\benchname{}: Benchmarking VLMs for Verifiable PCB Schematic Reconstruction from Images}

\author{%
  \begingroup\mdseries\begin{tabular}[t]{@{}c@{\qquad}c@{}}
  Qinpei Luo & Ruichun Ma\thanks{Ruichun Ma is the corresponding author.} \\
  University of California, San Diego & Microsoft Research Asia \\
  qpluo@ucsd.edu & ruichunma@microsoft.com \\[1.5ex]
  Xinyu Zhang & Lili Qiu \\
  University of California, San Diego &  The University of Texas at Austin \\
  xyzhang@ucsd.edu & lili@cs.utexas.edu \\
  \end{tabular}\endgroup%
}

\begin{document}
\maketitle

\begin{abstract}
Vision-language models (VLMs) have made promising progress in visual understanding, but it remains under-explored how well they can understand complex visual artifacts and construct practical engineering designs.
We introduce \benchname{}, a benchmark for verifiable printed circuit board~(PCB) schematic reconstruction from images, which comprises \numschemas{} samples from real hardware designs.
Reconstructing PCB schematic artifacts from images requires several capabilities together. The model must first recognize the hundreds of visual elements in the reference image, including circuit symbols, net labels and wiring connections, then reason about the relationships between these elements, before generating the structured Python code that produces native \kicad~schematic designs to complete an end-to-end engineering workflow.
We evaluate \nummodels~representative VLMs on \benchname{} in terms of symbol retrieval, electrical rule compliance, layout overlap, and netlist accuracy.
Our results show that even the strongest models struggle to reproduce circuit connectivity faithfully. The best model, \modelname{GPT-6-Astra}, achieves a mean netlist Jaccard of only 51.9\% for retrieval-mode reconstruction.
We find that the errors exist at several steps in the reconstruction pipeline.
These findings highlight how complex engineering tasks require a composition of VLM capabilities and provide a challenging end-to-end test of capabilities.



\end{abstract}

\section{Introduction}
\label{sec:intro}

\begin{figure*}
    \centering
    \includegraphics[width=0.99\linewidth]{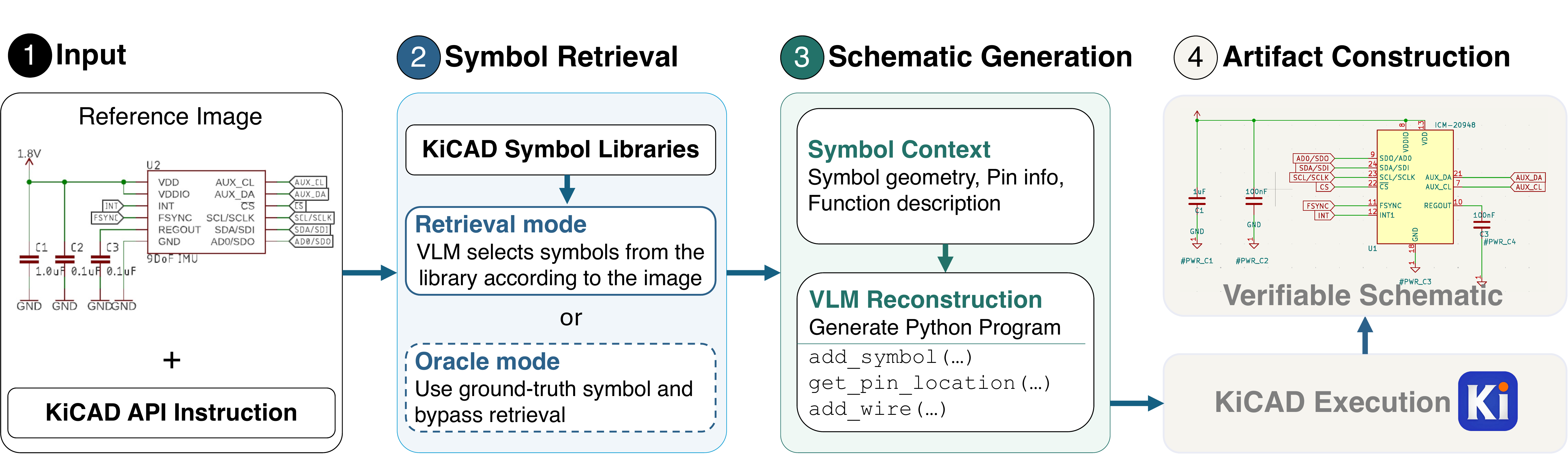}
    \caption{Overview of \benchname{}. The VLM receives a reference schematic image and generates a verifiable schematic through two phases: (1) symbol retrieval according to the reference image and \kicad~library, and (2) schematic generation using either retrieved symbols (retrieval mode) or ground-truth symbols (oracle mode), along with the reference image, to produce a native \kicad~schematic.}
    \label{fig:overview}
\end{figure*}

Frontier-model evaluation moves beyond question answering toward agents that complete workflows in professional software and deliver verifiable artifacts.
Benchmarks used by frontier labs, such as OSWorld and Agents' Last Exam (ALE), reflect this shift through execution-based tasks in realistic environments and long-horizon professional workflows~\cite{xie2024osworld,sun2026ale}.
For engineering domain agents, the tasks often require them to transform visual specifications into editable artifacts that satisfy functional constraints.
Several capabilities are involved in the workflow, including visual understanding, spatial reasoning, structured coding, and artifact construction.
Spatial benchmarks show that vision-language models (VLMs) can struggle with precise object relations and compositional spatial reasoning~\cite{wang2024spatialeval}, while recent benchmarks extend evaluation from understanding to spatially constrained generation~\cite{zhu2026gsibench}.
Together, these works establish visual reasoning and generation as important capabilities, but practical end-to-end reconstruction of engineering artifacts remains under-explored.


\qinpeiEdit{PCB schematic reconstruction provides a concrete setting: models must identify components, interpret electrical connections, and generate a native schematic whose connectivity and readability agree with the reference image.} OpenAI~\cite{openai2026physicalengineering} and Anthropic~\cite{anthropic2026claudeelectronics} have recently demonstrated that VLMs can perform PCB schematic generation, but they do not provide a public framework or benchmark for it.
Existing benchmarks commonly evaluate either \emph{visual understanding} (recognizing positions and relations) or \emph{code generation} (producing a structured output), but rarely test both abilities where \textbf{topological correctness is mandatory}.
\qinpeiEdit{Besides, for downstream verification and design, the model must generate a verifiable schematic that preserves this connectivity in a readable layout. Thus, reconstructing a schematic requires recognizing component symbols and pins, then interpreting wire paths and junctions to recover electrical connectivity.}

\qinpeiEdit{For PCB schematic visual understanding, OmniSch~\cite{lu2026omnisch} evaluates visual grounding and connectivity extraction, while Image2Net~\cite{xu2025image2net} and Circuit-Think~\cite{jiang2026circuitthink} study netlist recovery.
SchGen~\cite{luo2026schgen} generates PCB schematics from user-provided design requests without visual input, and Schemato~\cite{matsuo2024schemato} and Weave~\cite{gulgonul2026weave} generate them from supplied netlists.
HWE-Bench~\cite{qiu2026hwebench} evaluates requirement-driven circuit design, and PCB-Bench~\cite{lipcb} evaluates placement and routing reasoning from board-layout images.
These works address individual steps in the schematic design workflow.
However, we still lack an end-to-end benchmark that evaluates the whole workflow of reconstructing editable PCB schematics from images.
}

\qinpeiEdit{We therefore introduce \benchname{}, a benchmark for reconstructing native, verifiable PCB schematics from reference images (Figure~\ref{fig:overview}).
As summarized in Table~\ref{tab:benchmark_comparison}, it combines schematic image input, circuit symbol understanding and retrieval, editable schematic design generation, and automatic artifact construction and verification. 
The evaluation covers circuit validity, symbol retrieval accuracy, netlist connectivity accuracy, and overlap-based layout readability.}
\benchname{} contains \numschemas{} real-world schematic examples collected from open-source hardware designs across power, sensing, communication, and microcontroller applications. 
Each sample includes a reference image, symbol-instance annotations with library and component values, a reference netlist, and an editable reference \kicad~schematic.

\qinpeiEdit{Our evaluation follows the image-to-schematic workflow through symbol retrieval, code generation, and artifact construction.
In \emph{retrieval mode}, the VLM selects KiCad library symbols from the reference image; in \emph{oracle mode}, it receives ground-truth symbol identities.
In both modes, the VLM uses the image and symbol context to generate Python code, which is executed to produce a native, editable KiCad schematic for automatic evaluation.
Across \nummodels{} VLMs, the best-performing model, \modelname{GPT-6-Astra}, achieves only 51.9\% mean netlist Jaccard in retrieval mode and 83.4\% in oracle mode (Table~\ref{tab:main_results}).
Eleven models remain below 70\% even when supplied with ground-truth symbols.
Further analyses examine the effects of schematic complexity and reasoning effort, identify recurring errors in component recognition and pin-level connectivity, and characterize the trade-off between netlist accuracy and API cost.}


Our contributions are:
\begin{enumerate}[nosep]
    \item We introduce \benchname{}, a benchmark for end-to-end PCB schematic reconstruction from images, comprising \numschemas{} samples from real-world hardware designs. We will open-source the benchmark code and dataset.


    \item We present an evaluation protocol that decomposes the task workflow into verifiable stages: symbol retrieval, code-based generation, and KiCad schematic construction. Based on this, we compare comprehensive metrics including symbol retrieval accuracy, valid circuit rate, spatial violation, and netlist accuracy.

    \item Our evaluation of \nummodels{} VLMs reveals failures across multiple reconstruction stages, showing that success at individual steps does not ensure a faithful final schematic. These findings highlight the need to evaluate visual understanding, spatial reasoning, and artifact generation as an integrated, end-to-end engineering workflow. 
\end{enumerate}

\begin{table*}[t]
\centering
\footnotesize
\hypersetup{citecolor=black}
\colorlet{benchaccent}{black}
\colorlet{benchheader}{black!5}
\colorlet{benchrow}{black!5}
\definecolor{benchmuted}{gray}{0.45}
\newcommand{\benchhead}[1]{{\bfseries\color{benchaccent}\strut#1}}
\renewcommand{\cmark}{\textcolor{benchaccent}{\ding{51}}}
\renewcommand{\xmark}{\textcolor{benchmuted}{\ding{55}}}
\setlength{\tabcolsep}{5pt}
\setlength{\extrarowheight}{0.5pt}
\setlength{\aboverulesep}{0pt}
\setlength{\belowrulesep}{0pt}
\renewcommand{\arraystretch}{1.08}
\renewcommand{\tabularxcolumn}[1]{m{#1}}
\arrayrulecolor{benchaccent!65}
\caption{Comparison of representative EDA benchmarks and systems.}
\label{tab:benchmark_comparison}
\begin{tabularx}{\textwidth}{l*{6}{>{\centering\arraybackslash}X}}
\toprule[0.8pt]
\rowcolor{benchheader}
& \multicolumn{3}{c}{\benchhead{Dataset scale}}
& \multicolumn{3}{c}{\benchhead{Task coverage}} \\
\cmidrule(lr){2-4}\cmidrule(lr){5-7}
\rowcolor{benchheader}
\benchhead{Benchmark / system} &
\benchhead{Samples} &
\benchhead{Mean $C$} &
\benchhead{Max.\ $C$} &
\shortstack[c]{\benchhead{Image}\\[-1pt]\benchhead{input}} &
\shortstack[c]{\benchhead{Artifact}\\[-1pt]\benchhead{output}} &
\shortstack[c]{\benchhead{Artifact-based}\\[-1pt]\benchhead{verification}} \\
\midrule[0.45pt]
OmniSch~\cite{lu2026omnisch} &
1,854 & 59.00 & 537 & \cmark & \xmark & \xmark \\
Image2Net~\cite{xu2025image2net} &
2,914 & 19.48 & 93 & \cmark & \xmark & \xmark \\
Circuit-Think~\cite{jiang2026circuitthink} &
3,100 & 15.34 & 30 & \cmark & \xmark & \xmark \\
PCB-Bench~\cite{lipcb} &
174 & --- & --- & \cmark & \xmark & \xmark \\
HWE-Bench~\cite{qiu2026hwebench} &
300 & --- & --- & \xmark & \xmark & \cmark \\
SchGen~\cite{luo2026schgen} &
2,105 & 8.02 & 67 & \xmark & \cmark & \cmark \\
Schemato~\cite{matsuo2024schemato} &
10,428 & 21.03 & 81 & \xmark & \cmark & \xmark \\
Weave~\cite{gulgonul2026weave} &
3,460 & 27.42 & 231 & \xmark & \cmark & \cmark \\
\midrule[0.45pt]
\rowcolor{benchrow}
\textcolor{benchaccent}{\textbf{\benchname{} (ours)}} &
\textbf{\pgfmathprintnumber[fixed,precision=0,1000 sep={,},assume math mode]{\numschemas}} &
\textbf{65.12} & \textbf{1,890} & \cmark & \cmark & \cmark \\
\bottomrule[0.8pt]
\end{tabularx}
\arrayrulecolor{black}
\par\smallskip
{\footnotesize\raggedright
Schematic complexity is $C=S+L$, where $S$ counts placed symbol units and $L$ electrical net labels.
Rule-based verification denotes explicit design-constraint or exact connectivity checks.
\cmark{}: included; \xmark{}: absent; ---: unavailable statistic.\par}
\end{table*}

\section{Related Work}
\label{sec:related}

\subsection{Circuit Understanding and EDA Benchmarks}

Visual circuit understanding includes entity recognition, connectivity extraction, and geometric reasoning.
OmniSch~\cite{lu2026omnisch} evaluates visual grounding and the construction of geometry-aware netlist graphs from real-world schematic images.
Image2Net~\cite{xu2025image2net} studies analog circuit image-to-netlist conversion, while Circuit-Think~\cite{jiang2026circuitthink} explicitly structures this process into port identification, device recognition, and connection inference.
Other benchmarks assess complementary aspects of engineering understanding.
CircuitSense~\cite{akbari2025circuitsense} spans circuit perception, symbolic analysis, and design, while PCB-Bench~\cite{lipcb} evaluates reasoning about PCB placement, routing, and real-world design artifacts.
PCB-QA~\cite{10.1145/3811922} addresses text-grounded chip-datasheet questions.
These works establish the importance of both visual and symbolic reasoning in electronic design.
\benchname{} extends this evaluation setting to the reconstruction of native, editable schematics, with checks on their validity, netlist accuracy, and layout readability.

\subsection{Editable Schematic Generation}

Schematic generation systems differ in the information supplied to the generator.
Schemato~\cite{matsuo2024schemato} converts a given netlist into an editable LTspice schematic; Weave~\cite{gulgonul2026weave} performs deterministic netlist-to-schematic conversion with round-trip connectivity verification.
SchGen~\cite{luo2026schgen} and IoTGen~\cite{10.1145/3745756.3809239} use programmatic schematic representations for generation from natural-language requirements.
PCBSchemaGen~\cite{zou2026pcbschemagen} and pcbGPT~\cite{king2026pcbgpt} likewise combine specification-driven generation with structured validation.
HWE-Bench~\cite{qiu2026hwebench} evaluates board-level design from functional requirements and component datasheets through static electrical checks and behavioral simulation.

\benchname{} instead supplies a reference image, requiring the model to recover library-symbol identities and electrical connectivity before producing an editable KiCad schematic.
The input and output distinctions among the closest works are summarized in Table~\ref{tab:benchmark_comparison}.

\subsection{Visual Artifact Generation}

Image-to-code benchmarks also connect visual interpretation with structured artifact generation.
Design2Code~\cite{si2025design2code} and DesignBench~\cite{liu2026designbench} evaluate webpage reconstruction from screenshots, while Sketch2Code~\cite{wu2025sketch2code} studies interactive prototyping from sketches.
ChartMimic~\cite{yang2024chartmimic} evaluates chart-to-code generation; Vision2Code~\cite{periasami2026vision2code} covers multiple visual domains, and VCG-Bench~\cite{su2026vcgbench} evaluates editable diagram generation and editing through XML.
SpatialEdit~\cite{xiao2026spatialedit} and Graphic-Design-Bench~\cite{guo2026graphicdesignbench} further assess geometric fidelity and structured visual design.

\section{\benchname{}}
\label{sec:method}

\subsection{Task Definition}

\qinpeiEdit{
\benchname{} evaluates the reconstruction of native, verifiable PCB schematics from reference images, which requires the ability of visual perception and spatial/topological reasoning. Given a reference image, symbol library and \kicad~API, the model must identify the required library symbols, infer pin-level electrical connectivity, and generate Python code using a provided schematic-construction interface. Executing this code produces an editable \kicad~schematic, which is verifiable with the software for evaluation and downstream tasks.
}

\subsection{Evaluation Protocol}

The protocol comprises two phases: \emph{symbol retrieval} and \emph{schematic reconstruction} (Fig.~\ref{fig:overview}).
We compare two evaluation modes that differ only in the source of symbol context:
\textit{retrieval mode} uses model-selected library-symbol identities, whereas
\textit{oracle mode} uses the identities in the ground-truth schematic.
Both modes resolve symbol metadata from the same installed libraries and use the same schematic construction interface.

\paragraph{Phase~1: Symbol Retrieval.}
Given the reference image $I$ and a reconstruction request, the model selects relevant libraries and then candidate symbol identities from catalogs of each library.
Individual symbol instances are determined during reconstruction, which form a set $\hat{\mathcal{T}}$.
A shared library lookup enriches these identities with geometry details, pin information, function descriptions, and other metadata.

\paragraph{Phase~2: Schematic Reconstruction.}
In \textit{retrieval mode}, reconstruction uses the symbol context built from $\hat{\mathcal{T}}$.
In \textit{oracle mode}, symbol retrieval is bypassed and the symbol context is directly built from the distinct symbol identities present in the ground-truth schematic. Both conditions resolve symbol context from the same installed symbol libraries.
Given the reference image and the mode-specific symbol context, the model must infer the symbol instances, assign component values, construct the layout, infer connectivity, and generate corresponding Python code.
The code specifies symbol instances and component values, placements and orientations, label anchors, and wire connections.
The benchmark executes the code in a fresh process and exports the resulting schematic for evaluation.

The shared library collection includes standard KiCad and project-specific symbols. A symbol-equivalence registry groups verified definitions into component classes and records their pin roles. For example, the project-library resistor \texttt{CM5IO:R}, the rectangular-shaped \texttt{Device:R}, and the zigzag-shaped \texttt{Device:R\_US} belong to the same resistor class. In one-to-one symbol matching, a generated \texttt{Device:R\_US} can therefore match a reference \texttt{CM5IO:R} instance. For netlist comparison, the evaluator can align the two symmetric resistor terminals in either order when matching the connected nets.

Both evaluation modes use the same reconstruction instructions and KiCad construction API. The instructions ask the model to preserve visible component values, relative placements, orientations, net labels, and wiring. The symbol context provides pin numbers and coordinates in the library coordinate system. The model queries the API for each pin's sheet coordinates after placing and orienting its symbol. We request one complete Python program per attempt and execute it in a fresh process without feedback-based iteration.

\subsection{Schematic Construction API}

We expose the following core functions to the model for schematic construction, which are implemented in a Python interface to the KiCad schematic editor:

\begin{lstlisting}[style=py]
add_symbol(reference, name, position, value)
get_pin_location(reference, pin_number)
add_wire(point_A, point_B)
add_label(text, position)
\end{lstlisting}

The interface constructs a schematic through explicit symbol placements,
wire paths, and net labels.
\texttt{add\_symbol} places a library symbol with a specified value and position, while \texttt{get\_pin\_location} returns the coordinates of a numbered pin after placement, rotation, and mirroring.
\texttt{add\_wire} draws horizontal and vertical wire segments through the supplied points.
\texttt{add\_label} places a net label with a given text and position.
All coordinates are expressed in millimeters, with a top-left origin and axes extending rightward and downward.
For example, the model can connect two pins by querying their locations and specifying a wire path with any intermediate bends.
The interface performs no automatic routing or coordinate snapping,
so the model remains responsible for the resulting connectivity and
layout readability.

\subsection{Dataset Curation}


To evaluate reconstruction at different scales, \benchname{} contains
\numschemas{} examples derived from real PCB designs collected from
SparkFun~\cite{sparkfun_electronics}, GitHub, GitLab, and other public hardware
repositories with open-source licenses. The dataset contains schematics at two scales: complete full-board schematics and individual functional blocks.

\paragraph{Full-board schematics.}
The benchmark includes 1,174 full-board schematics from open-source hardware projects spanning embedded computing, sensing, power management, communication, motor control, and scientific instrumentation. These designs cover analog, digital, mixed-signal, and RF circuits, ranging from compact breakout and interface boards to multifunction control boards and computer motherboards.

\paragraph{Functional blocks.}
To include simpler schematics, we select 174 of the 1,174 boards and divide each along its functional boundaries into subcircuits such as power supplies, sensors, and communication modules. We reconstruct each block in \kicad and retain it as a separate benchmark input, yielding 997 functional blocks, which means they can be mereged as these 174 full boards.

\paragraph{Annotation and verification.}
Ten experts in PCB schematics produce and cross-check the manual annotations with consistent agreement, verifying component identities and values, pin-level connectivity, and layout against the source drawings.
We check that the curated schematics export nonempty KiCad netlists and verify that the block netlists, joined under the label-matching policy, preserve the connectivity of their source boards.
Each benchmark input is a single image rendered from its editable reference schematic, so the visual input and annotations describe the same schematic and layout.

\paragraph{Schematic Complexity.}

\begin{figure}[t]
    \centering
    \includegraphics[width=\linewidth]{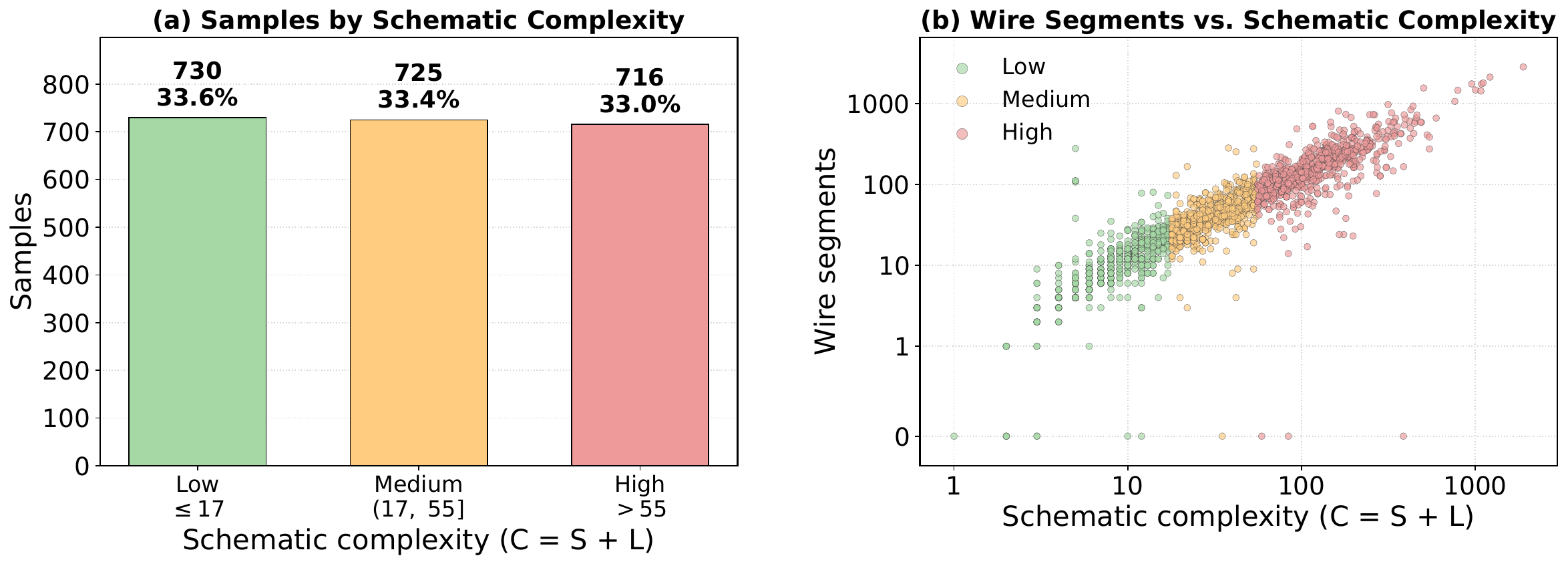}
    \caption{Schematic complexity in \benchname{}:
    \textbf{(a)} Distribution of samples across low, medium, and high complexity levels and
    \textbf{(b)} Electrical wire-segment count versus schematic complexity.}
    \label{fig:complexity}
\end{figure}

We define reference schematic complexity as $C=S+L$, where $S$ counts placed symbol units (symbol instances) and $L$ counts net labels.
We choose cutoffs at the empirical tertiles of the $C$ distribution, keeping equal-complexity samples together.
The resulting low ($C\leq17$), medium ($17<C\leq55$), and high ($C>55$) groups contain $730$, $725$, and $716$ samples, respectively (Figure~\ref{fig:complexity}a).
Figure~\ref{fig:complexity}b plots electrical wire-segment count against schematic complexity. We can observe that the number of wire segments follows a linear trend with the complexity, which indicates that the complexity metric is a good proxy for the wiring density of the schematics.

\section{Experiments}
\label{sec:experiments}



\begin{figure*}
    \centering
    \includegraphics[width=\linewidth]{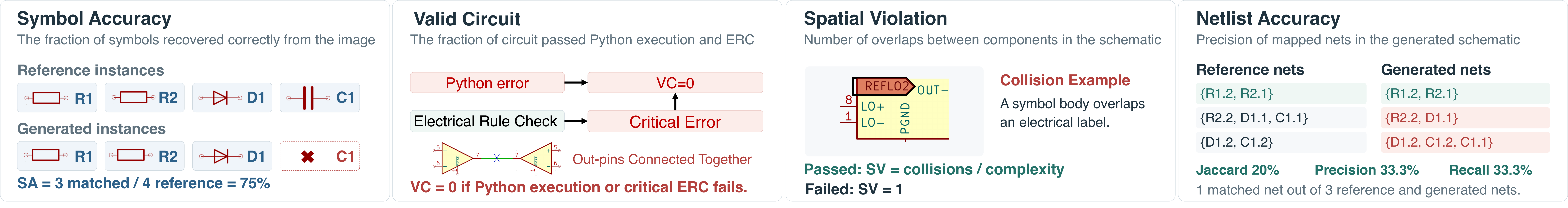}
    \caption{Evaluation metrics for generated schematics.}
    \label{fig:benchmark}
\end{figure*}

\subsection{Evaluation Metrics}
\label{sec:metrics}

We evaluate generated schematics through symbol recovery, validity, spatial overlap, and netlist agreement.
These metrics jointly assess the image-to-schematic workflow across symbol retrieval, code generation, and artifact construction; SA is measured on the generated schematic, not directly on the retrieved symbol list.

\textbf{Metric 1: Symbol Accuracy~(SA).}
SA is symbol recall: the fraction of reference symbol instances recovered in the
generated schematic, defined as the ratio of matched symbols to the total number of symbols in the reference schematic.
We built a shared symbol-equivalence registry that groups verified
functionally equivalent definitions across libraries, such as resistor symbols drawn in different styles. Thus, the SA metric can faithfully evaluate the model's ability to recognize the correct component type, even if it selects a different but equivalent symbol.

\textbf{Metric 2: Valid Circuit~(VC).}
VC is the fraction of all samples whose reconstructions pass two checks.
First, the generated Python code must execute successfully, without errors such as invalid symbol identifiers, pin numbers, or wire geometry.
Second, the schematic must pass the \kicad electrical rules check (ERC) with zero critical errors.
Noncritical diagnostics, such as undriven power pins, do not affect VC.
Passing these checks does not imply equivalence to the reference netlist.

\textbf{Metric 3: Spatial Violation~(SV).}
We count bounding-box collision pairs among symbol bodies, electrical net labels, and wires in the generated schematic. An eligible pair counts once if its boxes overlap by more than $0.01$\,mm along both axes.
SV is the mean failure-penalized collision count normalized by reference schematic complexity.
For a reconstruction that passes the VC checks, $s_i=v_i/C_i$, where $v_i$ is its collision-pair count and $C_i=S_i+L_i$ is the reference schematic's complexity.
A failed reconstruction receives $s_i=1$; passed ratios are not clipped.
SV complements netlist agreement by capturing overlaps that can obscure components or make connections difficult to trace. These defects can hinder inspection and editing even when the generated netlist matches the reference.

\textbf{Metric 4: Netlist Accuracy~(NA).}
NA compares the generated and reference netlists.
Each electrical endpoint is represented as a node $\mathbf{v}_i=(r_i,p_i)$, where $r_i$ identifies a symbol instance and $p_i$ its pin number.
Symbol instances are aligned using the same symbol-equivalence registry as SA.
Nodes sharing a net form a set $\mathcal{N}$, and the complete netlist is represented as $\mathcal{G}=\{\mathcal{N}_1,\ldots,\mathcal{N}_m\}$.
We report netlist Jaccard similarity, precision, and recall between the generated netlist $\mathcal{G}_{\mathrm{gen}}$ and reference netlist $\mathcal{G}_{\mathrm{gt}}$.
NA captures electrical connectivity independently of schematic geometry, supporting downstream PCB placement and routing.

For the main benchmark and netlist ablation, we report each metric's mean $\mu=\frac{1}{N}\sum_i x_i$ and standard error (SE) $\mathrm{SE}=\sqrt{\frac{1}{N^{2}}\sum_i(x_i-\mu)^2}$ over all $N$ per-sample scores.
These errors use the empirical variance with denominator $N$, assuming independent samples.

\subsection{Models Evaluated}

To evaluate end-to-end schematic reconstruction, we benchmark \nummodels{} representative VLMs on \benchname{}, covering multiple model families: \textbf{GPT Family} including \modelname{GPT-6-Astra}, \modelname{GPT-6-Luna}, \modelname{GPT-6.1-Sol}, \modelname{GPT-6.1-Terra}; \textbf{Claude Family} including \modelname{Claude-Opus-5.5}, \modelname{Claude-Sonnet-5.5}, and \modelname{Claude-Haiku-5.5}; \modelname{Gemini-4-Argon}; \modelname{Grok-4.6}; and mainstream \textbf{open-source models} including \modelname{DeepSeek-4.1-Flash}, \modelname{Gemma-4}, \modelname{Qwen-3.8-Flash}, and \modelname{Qwen-3.8-27B}.

\paragraph{Evaluation setup.}
\textbf{Retrieval mode} first performs symbol retrieval according to the reference image and then reconstructs the schematic using the retrieved symbol context.
\textbf{Oracle mode} directly uses the ground-truth symbol context from the reference schematic for reconstruction, bypassing the retrieval step. 
We evaluate each model in both modes on the whole dataset of \numschemas{} schematics, with the default reasoning level set to \texttt{high}. Each model is prompted with the same instructions and API, and we request one complete Python program per attempt without feedback-based iteration.

\subsection{Main Results}

Table~\ref{tab:main_results} reports the \nummodels{} models listed in Section~4.2 on the combined 2,171-schematic dataset.
Failed reconstructions receive normalized spatial violation equal to 1.0 and zero symbol/netlist accuracy.
All metrics are reported as mean $\pm$ SE across these same samples.

\textbf{Finding 1: Ground-truth symbol context helps, but does not ensure faithful reconstruction.}
Comparing retrieval and oracle modes, replacing retrieved symbol context with ground-truth symbols improves mean netlist Jaccard for all evaluated models. The gains range from 3.3 to 31.5 percentage points, with a median gain of 19.2 points. The median gain in VC is 3.4 points.
The difference is also evident among the highest-scoring models. For example, \modelname{GPT-6-Astra} achieves a retrieval-mode VC of $81.2\%$ and an oracle-mode VC of $89.8\%$, while its netlist Jaccard rises from $51.9\%$ to $83.4\%$. This comparison shows that the symbol context provided to reconstruction affects the quality of the final schematic.

Nevertheless, even with oracle-mode ground-truth symbol context, the best-performing model, \modelname{GPT-6-Astra}, achieves only 83.4\% mean netlist Jaccard, while 11 of the 13 models remain below 70\%. This shows that correct library-symbol identities do not by themselves ensure faithful connectivity reconstruction, especially for complex schematics with many components and connections, which still require the model to identify component instances, infer pin-level connectivity, and construct the final schematic.

\textbf{Finding 2: Passing electrical checks does not ensure correct connectivity.}
In retrieval mode, \modelname{Claude-Sonnet-5.5} passes execution and ERC on 70.8\% of inputs, yet its mean netlist Jaccard among the passing schematics is approximately 22.5\%. This gap illustrates why evaluating the completed engineering artifact requires reference-netlist comparison in addition to execution and electrical-rule checks.

\textbf{Finding 3: Model rankings depend on the evaluation criterion.}
\modelname{GPT-6.1-Terra} achieves the lowest failure-penalized spatial violation in both modes (0.230 in retrieval and 0.201 in oracle) and the highest retrieval-mode symbol accuracy (70.9\%). \modelname{GPT-6-Astra} achieves the highest netlist Jaccard in both modes (51.9\% and 83.4\%). These differences show that models lead on different aspects of schematic reconstruction, motivating joint evaluation of symbol recovery, validity, layout, and connectivity rather than treating any single score as evidence of reliable performance across the workflow.

\begin{table*}[t]
\centering
\caption{
Main results on \benchname{} under two evaluation modes.
``Retrieval (Ret.)'' uses symbols retrieved by the model, while
``Oracle (Ora.)'' replaces them with the ground-truth symbols.
SA is retrieval-mode symbol recall in the generated schematic.
VC is the execution-and-ERC pass rate; SV measures failure-penalized overlap density;
NA reports netlist Jaccard, precision, and recall.
Each cell shows the mean followed by its standard error.
\textbf{Bold} and \underline{underlining} rank the two highest unrounded mean scores
(lowest for SV). Failed reconstructions contribute 1 to SV and zero to SA/NA.
}
\label{tab:main_results}

\resulttablestyle

\begin{tabular*}{\textwidth}{@{\extracolsep{\fill}}l c cc cc cc cc cc}
\toprule

\multirow{3}{*}{\textbf{Model}}
& \multicolumn{1}{c}{\textbf{Symbols}}
& \multicolumn{10}{c}{\textbf{Schematic Reconstruction}} \\

\cmidrule(lr){2-2}
\cmidrule(lr){3-12}

& \multicolumn{1}{c}{SA (\%) $\uparrow$}
& \multicolumn{2}{c}{VC (\%) $\uparrow$}
& \multicolumn{2}{c}{SV $\downarrow$}
& \multicolumn{2}{c}{NA Jaccard (\%) $\uparrow$}
& \multicolumn{2}{c}{NA Precision (\%) $\uparrow$}
& \multicolumn{2}{c}{NA Recall (\%) $\uparrow$} \\

\cmidrule(lr){3-4}
\cmidrule(lr){5-6}
\cmidrule(lr){7-8}
\cmidrule(lr){9-10}
\cmidrule(lr){11-12}

&
&
Ret. & Ora.
& Ret. & Ora.
& Ret. & Ora.
& Ret. & Ora.
& Ret. & Ora. \\

\midrule

\modelname{GPT-6-Astra}
& \meanse[\underline]{69.7}{0.83}
& \meanse[\underline]{81.2}{0.84} & \meanse[\mathbf]{89.8}{0.65}
& \meanse[\underline]{0.304}{0.010} & \meanse[\underline]{0.216}{0.007}
& \meanse[\mathbf]{51.9}{0.97} & \meanse[\mathbf]{83.4}{0.71}
& \meanse[\mathbf]{55.2}{0.97} & \meanse[\mathbf]{85.4}{0.68}
& \meanse[\mathbf]{54.9}{0.97} & \meanse[\mathbf]{85.2}{0.69} \\

\modelname{GPT-6-Luna}
& \meanse{36.9}{0.89}
& \meanse{49.6}{1.07} & \meanse{57.1}{1.06}
& \meanse{0.586}{0.010} & \meanse{0.527}{0.010}
& \meanse{18.3}{0.73} & \meanse{40.5}{0.92}
& \meanse{21.2}{0.77} & \meanse{44.9}{0.95}
& \meanse{20.4}{0.76} & \meanse{44.1}{0.94} \\

\modelname{GPT-6.1-Sol}
& \meanse{65.1}{0.88}
& \meanse{76.1}{0.92} & \meanse{78.5}{0.88}
& \meanse{0.331}{0.009} & \meanse{0.327}{0.009}
& \meanse{48.4}{0.98} & \meanse{69.7}{0.89}
& \meanse{51.6}{0.98} & \meanse{72.5}{0.88}
& \meanse{51.3}{0.98} & \meanse{72.0}{0.88} \\

\modelname{GPT-6.1-Terra}
& \meanse[\mathbf]{70.9}{0.78}
& \meanse[\mathbf]{85.0}{0.77} & \meanse[\underline]{88.4}{0.69}
& \meanse[\mathbf]{0.230}{0.008} & \meanse[\mathbf]{0.201}{0.007}
& \meanse[\underline]{49.0}{0.97} & \meanse[\underline]{80.5}{0.75}
& \meanse[\underline]{52.8}{0.96} & \meanse[\underline]{82.9}{0.72}
& \meanse[\underline]{52.1}{0.96} & \meanse[\underline]{82.6}{0.73} \\

\modelname{Claude-Opus-5.5}
& \meanse{48.0}{0.92}
& \meanse{63.6}{1.03} & \meanse{61.7}{1.04}
& \meanse{0.444}{0.010} & \meanse{0.480}{0.016}
& \meanse{28.2}{0.86} & \meanse{46.0}{0.96}
& \meanse{32.0}{0.90} & \meanse{50.2}{0.98}
& \meanse{30.7}{0.88} & \meanse{49.0}{0.97} \\

\modelname{Claude-Sonnet-5.5}
& \meanse{43.9}{0.85}
& \meanse{70.8}{0.98} & \meanse{71.5}{0.97}
& \meanse{0.426}{0.010} & \meanse{0.433}{0.016}
& \meanse{15.9}{0.67} & \meanse{26.4}{0.77}
& \meanse{19.9}{0.73} & \meanse{32.6}{0.83}
& \meanse{18.4}{0.70} & \meanse{31.6}{0.80} \\

\modelname{Claude-Haiku-5.5}
& \meanse{26.7}{0.83}
& \meanse{36.3}{1.03} & \meanse{46.9}{1.07}
& \meanse{0.734}{0.009} & \meanse{0.671}{0.011}
& \meanse{12.5}{0.62} & \meanse{26.0}{0.82}
& \meanse{15.2}{0.68} & \meanse{30.2}{0.87}
& \meanse{14.1}{0.65} & \meanse{29.5}{0.85} \\

\modelname{Gemini-4-Argon}
& \meanse{60.2}{0.93}
& \meanse{69.4}{0.99} & \meanse{70.8}{0.98}
& \meanse{0.390}{0.009} & \meanse{0.396}{0.015}
& \meanse{43.1}{0.96} & \meanse{63.1}{0.95}
& \meanse{46.6}{0.97} & \meanse{65.9}{0.95}
& \meanse{45.8}{0.97} & \meanse{65.0}{0.95} \\

\modelname{Grok-4.6}
& \meanse{46.4}{0.91}
& \meanse{59.0}{1.06} & \meanse{65.5}{1.02}
& \meanse{0.519}{0.017} & \meanse{0.468}{0.009}
& \meanse{25.4}{0.81} & \meanse{52.5}{0.96}
& \meanse{29.5}{0.86} & \meanse{56.5}{0.97}
& \meanse{28.4}{0.84} & \meanse{55.7}{0.96} \\

\modelname{DeepSeek-4.1-Flash}
& \meanse{40.4}{0.93}
& \meanse{50.6}{1.07} & \meanse{56.1}{1.06}
& \meanse{0.586}{0.010} & \meanse{0.542}{0.009}
& \meanse{23.8}{0.81} & \meanse{43.0}{0.96}
& \meanse{27.0}{0.85} & \meanse{46.7}{0.98}
& \meanse{26.4}{0.84} & \meanse{45.8}{0.97} \\

\modelname{Gemma-4}
& \meanse{7.7}{0.50}
& \meanse{12.8}{0.72} & \meanse{13.3}{0.73}
& \meanse{0.931}{0.013} & \meanse{0.926}{0.010}
& \meanse{2.6}{0.30} & \meanse{5.9}{0.45}
& \meanse{3.2}{0.34} & \meanse{7.2}{0.50}
& \meanse{2.9}{0.32} & \meanse{6.7}{0.48} \\

\modelname{Qwen-3.8-Flash}
& \meanse{34.9}{0.90}
& \meanse{44.7}{1.07} & \meanse{48.2}{1.07}
& \meanse{0.693}{0.030} & \meanse{0.611}{0.010}
& \meanse{18.0}{0.71} & \meanse{34.6}{0.91}
& \meanse{21.3}{0.77} & \meanse{38.3}{0.95}
& \meanse{20.5}{0.75} & \meanse{37.6}{0.94} \\

\modelname{Qwen-3.8-27B}
& \meanse{28.4}{0.84}
& \meanse{38.0}{1.04} & \meanse{36.2}{1.03}
& \meanse{0.718}{0.014} & \meanse{0.735}{0.015}
& \meanse{12.8}{0.61} & \meanse{22.7}{0.79}
& \meanse{15.6}{0.67} & \meanse{26.0}{0.84}
& \meanse{14.9}{0.65} & \meanse{25.4}{0.83} \\

\bottomrule
\end{tabular*}
\end{table*}

\subsection{Performance by Schematic Complexity}

\begin{figure*}[t]
    \centering
    \begin{subfigure}[b]{0.495\textwidth}
        \centering
        \includegraphics[width=\linewidth]{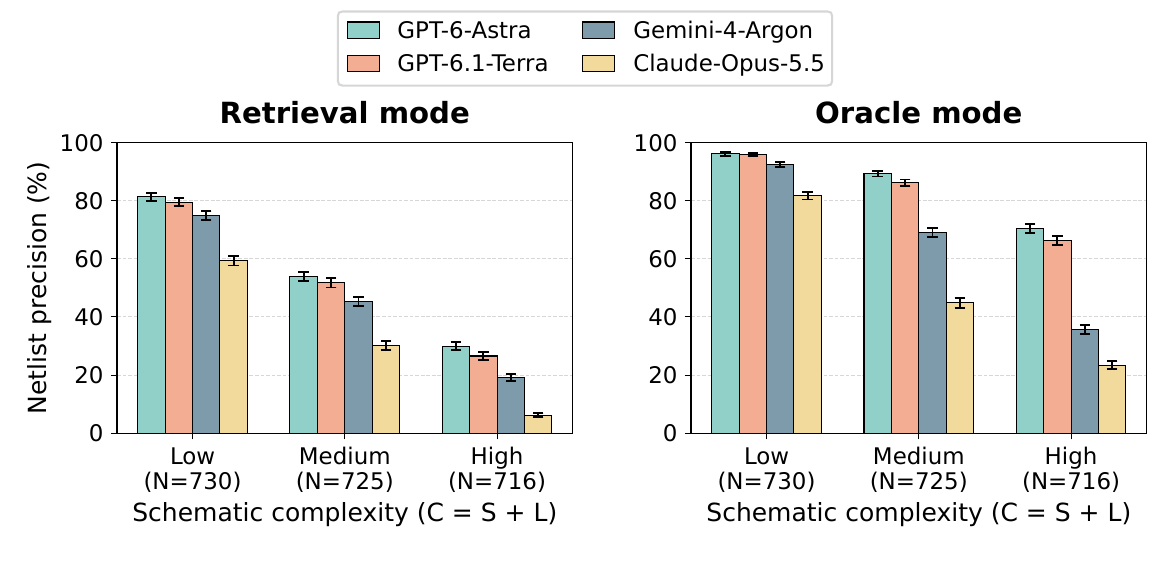}
        \caption{Netlist precision for four representative models.}
        \label{fig:mbc1}
    \end{subfigure}
    \hfill
    \begin{subfigure}[b]{0.495\textwidth}
        \centering
        \includegraphics[width=\linewidth]{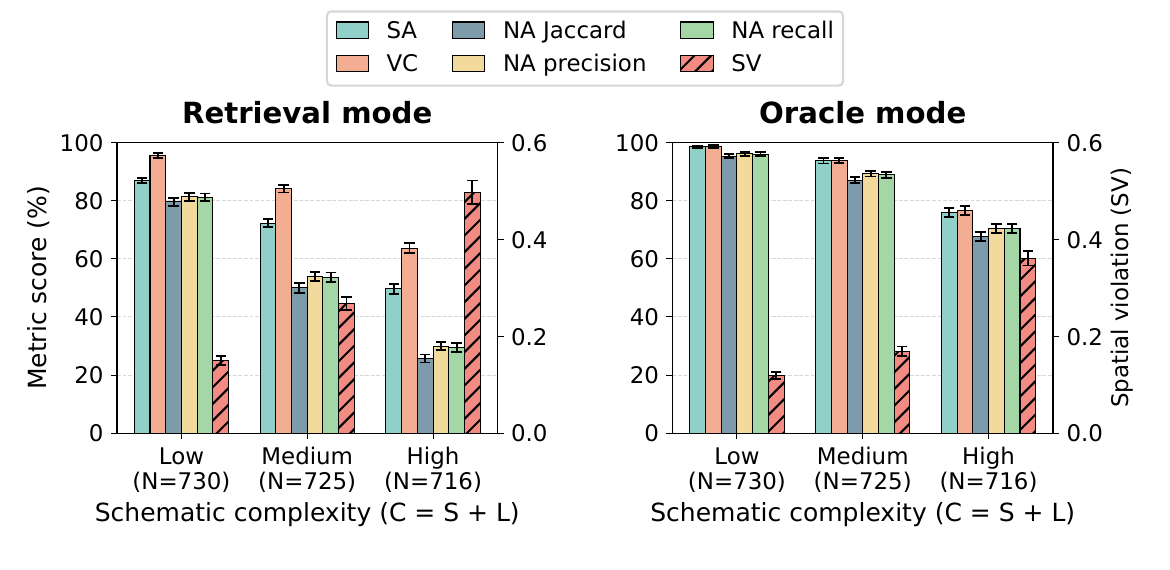}
        \caption{Full metrics for \modelname{GPT-6-Astra}.}
        \label{fig:mbc2}
    \end{subfigure}
    \caption{Performance by reference schematic complexity $C$.
    In (b), hatched SV bars are shown on the right axis; all other metrics are percentages on the left axis.}
    \label{fig:mbc}
\end{figure*}

For \modelname{GPT-6-Astra} (Fig.~\ref{fig:mbc2}), retrieval-mode VC falls from $95.5\%$ on low-complexity schematics to $63.7\%$ on high-complexity ones, while netlist Jaccard falls from $79.6\%$ to $25.7\%$.
Nevertheless, oracle-mode symbol context improves high-complexity VC and netlist Jaccard to $76.7\%$ and $67.6\%$, respectively, but does not eliminate the complexity-related gap, showing that ground-truth symbol context alone does not ensure reliable reconstruction of complex schematics.
Retrieval-mode SV rises from $0.150$ at low schematic complexity to $0.497$ at high schematic complexity.
For \modelname{GPT-6-Astra}, oracle-mode SV takes values of $0.119$, $0.169$, and $0.361$ across the low-, medium-, and high-complexity groups, respectively. These failure-penalized scores reflect both spatial overlap and reconstruction failures.

In Fig.~\ref{fig:mbc1}, \modelname{GPT-6-Astra} and \modelname{GPT-6.1-Terra} lead low-complexity oracle-mode netlist precision at $96.1\%$ and $95.9\%$.
On high-complexity schematics, \modelname{GPT-6-Astra} leads at $70.5\%$, followed by \modelname{GPT-6.1-Terra} at $66.3\%$, \modelname{Gemini-4-Argon} at $35.7\%$, and \modelname{Claude-Opus-5.5} at $23.4\%$.
\modelname{GPT-6-Astra} also leads this comparison in high-complexity retrieval mode at $30.0\%$. 
The higher netlist precision of \modelname{GPT-6-Astra} and \modelname{GPT-6.1-Terra} on high-complexity schematics shows stronger connectivity reconstruction than the other two models in this comparison.

\subsection{Performance by Reasoning Level}

\begin{table*}[t]
\centering
\caption{Effect of reasoning effort on \modelname{GPT-6-Astra}.}
\label{tab:reasoning}

\resulttablestyle

\begin{tabular*}{\textwidth}{@{\extracolsep{\fill}}l c c c c c c c}
\toprule
\textbf{Level} &
\textbf{Mode} &
SA &
VC &
SV &
NA Jaccard &
NA Precision &
NA Recall \\
\midrule

\multirow{2}{*}{Light} & Ret. & \meanse{59.2}{0.92} & \meanse{70.8}{0.98} & \meanse{0.410}{0.015} & \meanse{40.0}{0.95} & \meanse{43.8}{0.97} & \meanse{42.5}{0.96} \\
 & Ora. & \meanse{78.6}{0.87} & \meanse{79.2}{0.87} & \meanse{0.338}{0.008} & \meanse{68.1}{0.88} & \meanse{72.1}{0.87} & \meanse{70.7}{0.87} \\
\addlinespace[2pt]
\multirow{2}{*}{Medium} & Ret. & \meanse{59.4}{0.93} & \meanse{69.4}{0.99} & \meanse{0.406}{0.009} & \meanse{43.4}{0.98} & \meanse{46.5}{0.99} & \meanse{45.7}{0.99} \\
 & Ora. & \meanse{78.4}{0.87} & \meanse{78.8}{0.88} & \meanse{0.333}{0.008} & \meanse{71.0}{0.89} & \meanse{73.6}{0.88} & \meanse{72.9}{0.88} \\
\addlinespace[2pt]
\multirow{2}{*}{High} & Ret. & \meanse{69.7}{0.83} & \meanse{81.2}{0.84} & \meanse{0.304}{0.010} & \meanse{51.9}{0.97} & \meanse{55.2}{0.97} & \meanse{54.9}{0.97} \\
 & Ora. & \meanse{89.5}{0.65} & \meanse{89.8}{0.65} & \meanse{0.216}{0.007} & \meanse{83.4}{0.71} & \meanse{85.4}{0.68} & \meanse{85.2}{0.69} \\
\addlinespace[2pt]
\multirow{2}{*}{Extra high} & Ret. & \meanse[\underline]{70.9}{0.82} & \meanse[\underline]{82.5}{0.81} & \meanse[\underline]{0.280}{0.009} & \meanse[\underline]{52.8}{0.97} & \meanse[\underline]{56.0}{0.97} & \meanse[\underline]{55.8}{0.97} \\
 & Ora. & \meanse[\underline]{90.4}{0.62} & \meanse[\underline]{90.7}{0.62} & \meanse[\underline]{0.200}{0.007} & \meanse[\underline]{84.8}{0.69} & \meanse[\underline]{86.6}{0.66} & \meanse[\underline]{86.4}{0.67} \\
\addlinespace[2pt]
\multirow{2}{*}{Max} & Ret. & \meanse[\mathbf]{81.6}{0.55} & \meanse[\mathbf]{90.4}{0.51} & \meanse[\mathbf]{0.186}{0.006} & \meanse[\mathbf]{70.2}{0.72} & \meanse[\mathbf]{72.5}{0.70} & \meanse[\mathbf]{72.5}{0.70} \\
 & Ora. & \meanse[\mathbf]{93.6}{0.44} & \meanse[\mathbf]{93.8}{0.44} & \meanse[\mathbf]{0.161}{0.005} & \meanse[\mathbf]{90.0}{0.49} & \meanse[\mathbf]{91.1}{0.47} & \meanse[\mathbf]{91.0}{0.47} \\

\bottomrule
\end{tabular*}
\end{table*}

Table~\ref{tab:reasoning} reports five reasoning levels of \modelname{GPT-6-Astra}.
It shows that \texttt{Max} has the best observed means across the reported metrics, followed by \texttt{Extra high}. Reported means generally improve with reasoning effort, although VC and oracle-mode SA are not strictly monotonic. These scores characterize final schematic quality rather than measuring visual recognition and connectivity reasoning separately.

\subsection{Ablation: Reconstruction with a Ground-Truth Netlist}

\begin{table*}[t]
\centering
\caption{
Ablation study on providing the ground-truth netlist in oracle mode.
}
\label{tab:ablation_netlist}

\resulttablestyle

\begin{tabular*}{\textwidth}{@{\extracolsep{\fill}}l c c c c c c}
\toprule
\textbf{Model}
& \textbf{GT Netlist}
& VC $\uparrow$
& SV $\downarrow$
& NA Jaccard $\uparrow$
& NA Precision $\uparrow$
& NA Recall $\uparrow$ \\
\midrule

\multirow{2}{*}{\modelname{GPT-6-Astra}}
& \XSolidBrush
& \meanse{89.8}{0.65}
& \meanse{0.216}{0.007}
& \meanse{83.4}{0.71}
& \meanse{85.4}{0.68}
& \meanse{85.2}{0.69} \\

& \Checkmark
& \cellcolor{gray!10}\meanse[\mathbf]{93.3}{0.54}
& \cellcolor{gray!10}\meanse[\mathbf]{0.186}{0.006}
& \cellcolor{gray!10}\meanse[\mathbf]{92.0}{0.56}
& \cellcolor{gray!10}\meanse[\mathbf]{92.3}{0.56}
& \cellcolor{gray!10}\meanse[\mathbf]{92.3}{0.56} \\

\addlinespace[2pt]

\multirow{2}{*}{\modelname{Claude-Opus-5.5}}
& \XSolidBrush
& \meanse{61.7}{1.04}
& \meanse{0.480}{0.016}
& \meanse{46.0}{0.96}
& \meanse{50.2}{0.98}
& \meanse{49.0}{0.97} \\

& \Checkmark
& \cellcolor{gray!10}\meanse[\mathbf]{70.7}{0.98}
& \cellcolor{gray!10}\meanse[\mathbf]{0.463}{0.010}
& \cellcolor{gray!10}\meanse[\mathbf]{54.6}{0.92}
& \cellcolor{gray!10}\meanse[\mathbf]{61.1}{0.93}
& \cellcolor{gray!10}\meanse[\mathbf]{57.5}{0.92} \\

\addlinespace[2pt]

\multirow{2}{*}{\modelname{Gemini-4-Argon}}
& \XSolidBrush
& \meanse{70.8}{0.98}
& \meanse{0.396}{0.015}
& \meanse{63.1}{0.95}
& \meanse{65.9}{0.95}
& \meanse{65.0}{0.95} \\

& \Checkmark
& \cellcolor{gray!10}\meanse[\mathbf]{75.4}{0.92}
& \cellcolor{gray!10}\meanse[\mathbf]{0.337}{0.009}
& \cellcolor{gray!10}\meanse[\mathbf]{69.7}{0.91}
& \cellcolor{gray!10}\meanse[\mathbf]{72.6}{0.91}
& \cellcolor{gray!10}\meanse[\mathbf]{70.9}{0.91} \\

\addlinespace[2pt]

\multirow{2}{*}{\modelname{Grok-4.6}}
& \XSolidBrush
& \meanse{65.5}{1.02}
& \meanse{0.468}{0.009}
& \meanse{52.5}{0.96}
& \meanse{56.5}{0.97}
& \meanse{55.7}{0.96} \\

& \Checkmark
& \cellcolor{gray!10}\meanse[\mathbf]{71.0}{0.97}
& \cellcolor{gray!10}\meanse[\mathbf]{0.422}{0.010}
& \cellcolor{gray!10}\meanse[\mathbf]{65.2}{0.96}
& \cellcolor{gray!10}\meanse[\mathbf]{67.9}{0.96}
& \cellcolor{gray!10}\meanse[\mathbf]{66.4}{0.96} \\

\bottomrule
\end{tabular*}
\end{table*}

We further investigate a privileged-information setting in which the ground-truth netlist is provided alongside the reference image and ground-truth symbol context. As shown in Table~\ref{tab:ablation_netlist}, \modelname{GPT-6-Astra} achieves the highest VC and netlist Jaccard, improving from 89.8\% to 93.3\% and from 83.4\% to 92.0\%, respectively. 
All four models improve VC and all three NA scores when the netlist is provided. \modelname{Grok-4.6} shows the largest netlist Jaccard improvement, from 52.5\% to 65.2\%, while \modelname{Claude-Opus-5.5} shows the largest VC improvement, from 61.7\% to 70.7\%. Failure-penalized SV also decreases for every model, reflecting changes in validity and spatial overlap rather than establishing improved layout readability on its own. These results show that supplying explicit connectivity improves reconstruction but does not guarantee a faithful schematic at the end of the workflow.

\section{Analysis and Discussion}

\subsection{Failure Case Analysis}
We examine all retrieval-mode samples from \modelname{GPT-6-Astra} with \texttt{High} reasoning level. We quantify four types using saved metrics as shown below.

\textbf{Type~A: Missed or Wrong Symbol (46.5\%)}: The symbol comparisons flag outputs with symbol precision or recall below 1, indicating missing, extra, or mismatched symbols. These outputs pass execution and ERC but do not recover the reference component inventory.

\textbf{Type~B: Connection Errors (43.5\%)}: We combine \emph{Netlist Mismatch} (895 cases; 41.2\%) and \emph{Failed/Error Wiring} (49 cases; 2.3\%), totaling 944 cases. The topology mismatches include 44 outputs with perfect symbol precision and recall. Failed/Error wiring mainly arises from wrong placement of symbols, which leads to unresolvable connections.

\textbf{Type~C: Wrong Pin Assignment (0.1\% explicit pin errors)}: Three executions fail pin resolution: two reference pins absent from the selected symbol unit, and one encounters a pin with multiple drawing locations.

\textbf{Type~D: Execution Errors (11.4\%)}: The 247 execution failures include 156 explicit symbol/library lookup errors (7.2\%) and 42 other runtime errors (1.9\%), including the pin and naming errors above.

The dominant errors occur when the VLM identifies individual component instances and infers pin connections. High-resolution crops of symbols and reference designators could improve instance recognition. To improve connectivity, the VLM could trace wires through junctions and crossings, resolve shared net labels, and verify the resulting pin-to-net graph against the source image before generating the schematic.

\subsection{API Cost Analysis}

\begin{figure}[t]
    \centering
    \includegraphics[width=0.99\linewidth]{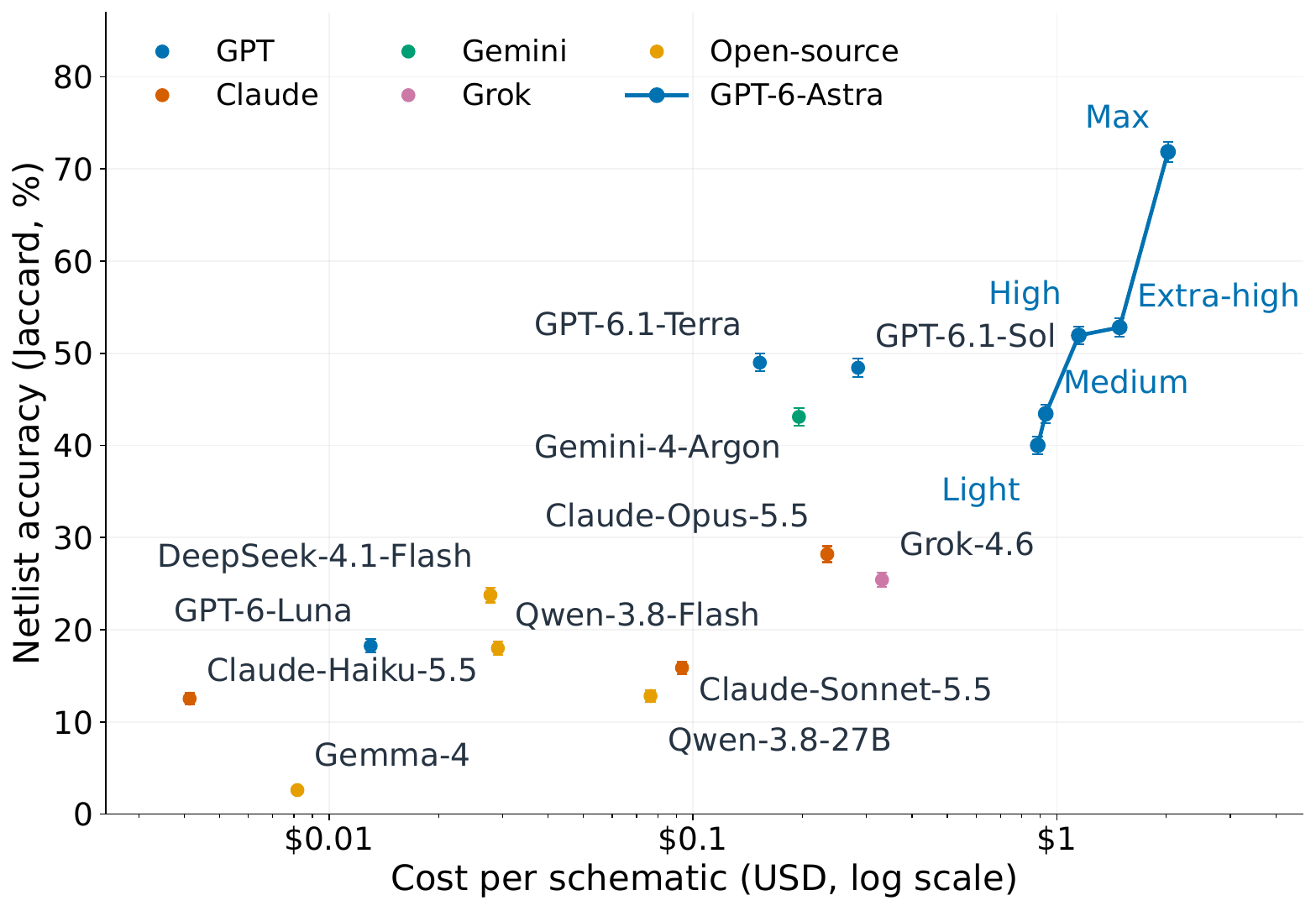}
    \caption{Netlist accuracy versus API cost per schematic across all models/reasoning levels under retrieval mode.}
    \label{fig:reasoning_levels}
\end{figure}

Fig.~\ref{fig:reasoning_levels} compares retrieval-mode netlist Jaccard with API cost per schematic. \modelname{GPT-6.1-Terra} reaches 49.0\% Jaccard at \$0.15 per schematic, within 2.9 percentage points of \modelname{GPT-6-Astra} at \texttt{High} (51.9\%, \$1.15). We can observe a clear performance boost of \modelname{GPT-6-Astra} when increasing the reasoning level from \texttt{Extra high} to \texttt{Max}, while the API cost rises to \(1.4\times\) the previous cost. The performance gain from \texttt{High} to \texttt{Extra high} is smaller, while the cost rises to \(1.3\times\) the previous cost. This suggests that the reasoning level can be tuned to balance performance and cost for practical applications.

\section{Conclusion}
\label{sec:conclusion}

We presented \benchname{}, a benchmark for end-to-end reconstruction of verifiable PCB schematics from reference images.
With \numschemas{} real-world examples, it connects symbol retrieval, code-based generation, and native \kicad{} schematic construction, with automatic evaluation of symbol recovery, electrical rule compliance, layout readability, and netlist connectivity.
Experiments with \nummodels{} VLMs show that faithful connectivity reconstruction remains challenging: the best model achieves only 51.9\% mean netlist Jaccard in retrieval mode.
Ground-truth symbol context improves performance but does not eliminate connectivity errors.
Our analyses identify failures across multiple reconstruction stages, examine the effects of schematic complexity and reasoning effort, and characterize the accuracy--cost trade-off.
These findings highlight the need to integrate visual understanding, spatial reasoning, and structured artifact generation for complex engineering tasks.
We believe \benchname{} provides a foundation for end-to-end evaluation of multimodal agents and advances research on verifiable engineering artifact generation.

\section*{LLM Usage Statement}
We use the VLMs listed in Section~\ref{sec:experiments} for the benchmark experiments, as described in the evaluation protocol.
We used GitHub Copilot to assist with manuscript revision, language editing, and LaTeX formatting.
The authors take responsibility for the scientific content, experimental results, and final manuscript.

{
    \small
    \bibliographystyle{ieeenat_fullname}
    \bibliography{references}
}

\clearpage
\definecolor{suppblue}{HTML}{264653}
\definecolor{suppgray}{HTML}{F4F6F7}
\definecolor{supporange}{HTML}{B25437}
\hypersetup{colorlinks=true,allcolors=suppblue}
\lstdefinestyle{supptext}{
  basicstyle=\ttfamily\footnotesize,
  backgroundcolor=\color{suppgray},
  frame=leftline,
  rulecolor=\color{suppblue},
  framesep=4pt,
  breaklines=true,
  columns=fullflexible,
  keepspaces=true,
  showstringspaces=false,
  xleftmargin=4pt,
  xrightmargin=3pt
}
\lstdefinestyle{suppcode}{style=supptext,language=Python}
\lstdefinestyle{suppprompt}{
  style=supptext,
  basicstyle=\ttfamily\fontsize{7.6}{9.2}\selectfont,
  breakindent=3pt
}

\newcommand{\casepanel}[2]{%
  \begin{minipage}[t]{.319\textwidth}
    \centering\small\textbf{#1}\par\smallskip
    #2
  \end{minipage}}
\appendix
\setcounter{figure}{0}
\setcounter{table}{0}
\renewcommand{\theHfigure}{supp.\arabic{figure}}
\renewcommand{\theHtable}{supp.\arabic{table}}
\renewcommand{\thefigure}{S\arabic{figure}}
\renewcommand{\thetable}{S\arabic{table}}

\raggedbottom
\maketitlesupplementary
\noindent
This supplement describes dataset construction, the reconstruction protocol, and artifact scoring. We report the distribution of outcomes across the 13-model baseline and show paired model reconstructions at all three reference complexity levels.

\section{Dataset Construction}
\label{sec:supp-dataset}

\paragraph{Full-board collection.}
We first collect 1,174 full-board PCB schematics from public hardware sources, including SparkFun, GitHub, and GitLab. 
We exclude empty pages, duplicate or superseded files, unsupported schematics, and sources without verified applicable license terms. 
If the embedded definition differs from the existing library symbol, we assign a new library identity and retain its original body and pin definitions.

\begin{figure*}[t]
  \centering
  \begin{minipage}[c]{.36\textwidth}
    \centering
    \small\textbf{USB-C block}\par\smallskip
    \includegraphics[width=\linewidth,height=1.11in,keepaspectratio]{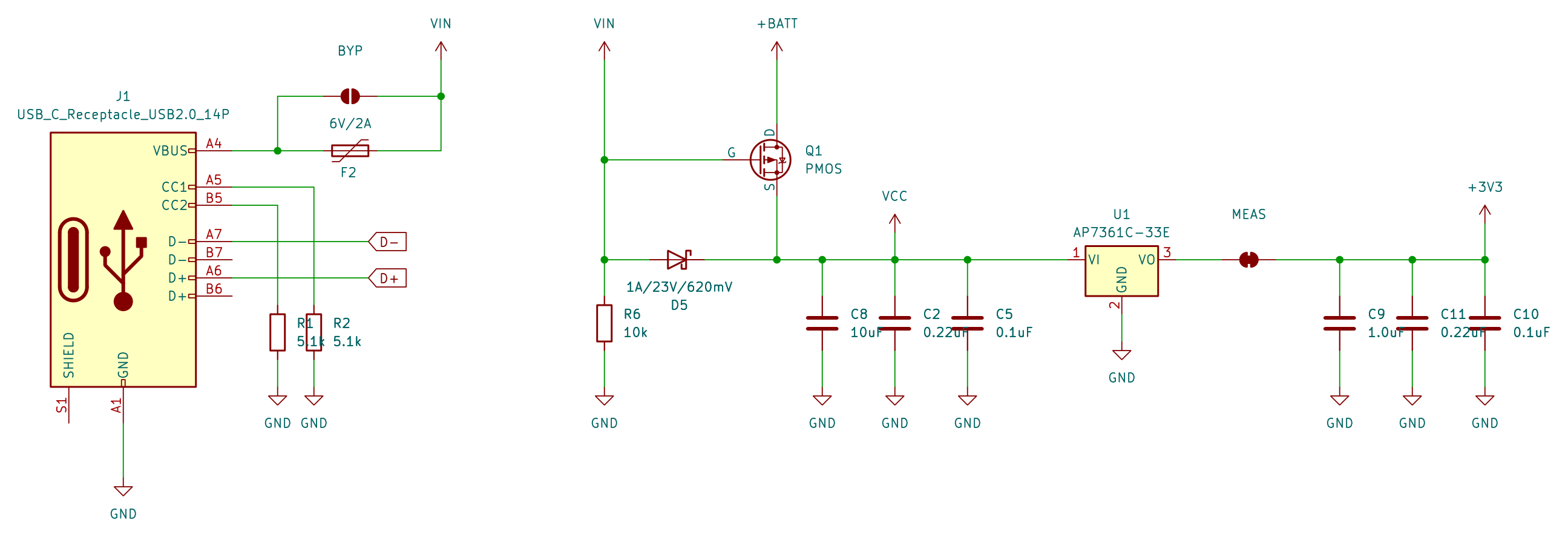}\par\medskip
    \small\textbf{Power block}\par\smallskip
    \includegraphics[width=\linewidth,height=1.11in,keepaspectratio]{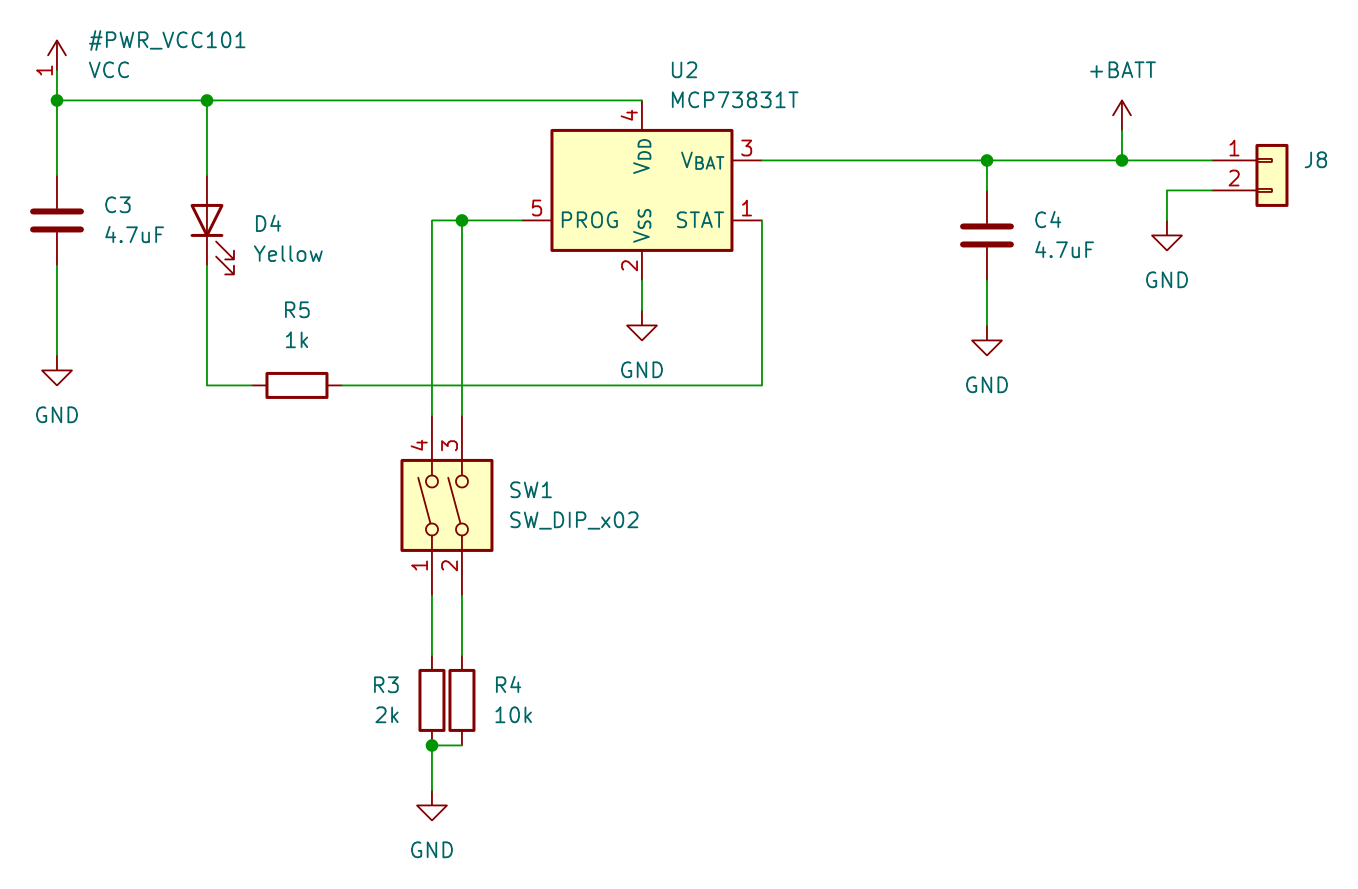}
  \end{minipage}\hfill
  \begin{minipage}[c]{.60\textwidth}
    \centering
    \small\textbf{Full-board MicroMod sheet}\par\smallskip
    \includegraphics[width=\linewidth,height=2.52in,keepaspectratio]{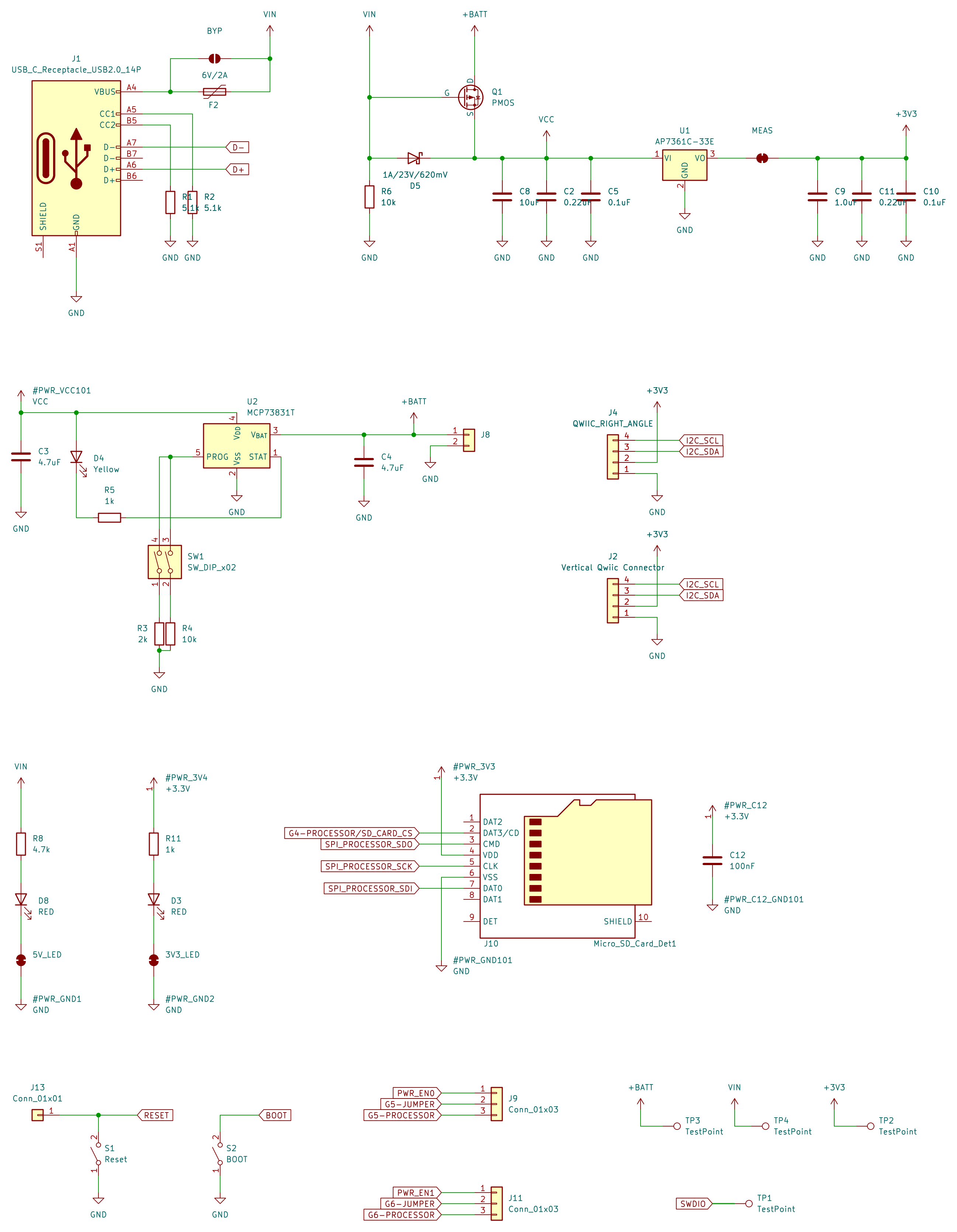}
  \end{minipage}
  \caption{Two blocks separated from the SparkFun MicroMod Main Board Double and the corresponding full-board sheet. Each block preserves the layout of its region on the board. Shared labels preserve electrical connections between blocks.}
  \label{fig:supp-blocks}
\end{figure*}

\paragraph{Block-level separation.}
To cover a range of real-world design complexities, we randomly select a subset of 174 boards and divide them into block-level schematics, which are partial blocks of full boards and are less complex. We asked ten PCB design experts to separate and examine the PCB schematics at both full-board and functional-block levels.
Annotators use the boundaries in the source schematic to identify subcircuits such as power supplies, microcontrollers, and communication interfaces. They reconstruct each block in \kicad and cross-check symbol identities and values, placements, and pin-level connectivity against the source drawing. Each block keeps the layout of its region on the board. 
%
We verify that the union of the block netlists under this label policy matches the full-board netlist. This yields 997 functional blocks and 2,171 inputs in total. Each editable reference supplies the ground-truth schematic, the symbol-instance inventory, and the exported netlist. Figure~\ref{fig:supp-blocks} shows two blocks separated from one board and the full-board sheet.

\paragraph{Reference image rendering.}
\kicad exports each editable reference with its embedded symbol definitions. The renderer removes the drawing sheet and hides ancillary symbol properties in a temporary copy. It preserves the electrical geometry and the visible reference and value fields. It crops to visible content with 2.54\,mm of padding and rasterizes at a nominal 300\,DPI, with uniform scaling when an image falls outside the allowed size range. 

\paragraph{Complexity groups.}
We use \(C=S+L\), with \(S\) the number of placed symbol units and \(L\) the number of local, global, and hierarchical net labels. We retain ties when forming the empirical tertiles. The resulting low (\(C\leq 17\)), medium (\(17<C\leq 55\)), and high (\(C>55\)) groups contain 730, 725, and 716 evaluated inputs, respectively. A sheet with many labeled connector pins can have high \(C\) even when it contains relatively few symbols.


\section{Reconstruction Protocol}
\label{sec:supp-protocol}

\paragraph{Model inputs.}
Table~\ref{tab:supp-modes} gives the information available in each setting. Retrieval begins with library selection from the catalog. The benchmark automatically adds \texttt{Device} and \texttt{power} to the selected libraries as they provide the essential symbols of almost all schematics, then supplies catalog entries of the selected libraries in batches, and checks that returned library--symbol pairs occur in the supplied list. Both reconstruction modes look up the chosen library definitions through the same API. A symbol record contains the library name, symbol name, description, unit bounds, and pin numbers, offsets, and roles. Oracle supplies the distinct reference library identities. The model still infers the number, values, placement, and connections of their instances from the image.

\begin{table}[t]
\centering\small
\caption{Information provided to the code-generation call. All three settings attach the same reference image.}
\label{tab:supp-modes}
\begin{tabularx}{\columnwidth}{@{}p{.30\columnwidth}X@{}}
\toprule
\textbf{Setting} & \textbf{Context supplied with image}\\
\midrule
Retrieval & Metadata for the model-selected library identities.\\
Oracle & Metadata for the distinct reference library identities.\\
Netlist ablation & Oracle symbol context and a compact listing of reference components, values, and named nets with their member pins.\\
\bottomrule
\end{tabularx}
\end{table}

\paragraph{Generation and execution.}
The main comparison evaluates the same 2,171 inputs with each of the 13 models in both modes. The main results use the default high reasoning setting. The reasoning sweep changes the requested effort for \modelname{GPT-6-Astra}. Each attempt requests one complete Python program for reconstruction. The evaluator extracts the Python, executes it in a fresh process, and exports the \texttt{sch} object. The benchmark records Python exceptions and execution timeouts. Where export succeeds after an exception, it retains the incomplete artifact for inspection. The dataset-level scores apply the failure penalties in Section~\ref{sec:supp-scoring}.

\paragraph{Schematic construction API.}
The model supplies exact library IDs and pin numbers. Sheet coordinates use millimeters, with \(x\) increasing to the right and \(y\) increasing downward. A pin query applies placement, unit, rotation, and mirroring to the library definition. Wire paths contain explicit horizontal and vertical segments. A bare interior crossing remains electrically separate. To connect the crossing, the code includes an endpoint at that location or attaches a pin or label there. Equal label text connects separated wire segments subject to \kicad's label scopes.

\begin{lstlisting}[style=suppcode, title={Python API example}]
from modules.kicad_sch_api import (
    create_schematic,
)

sch = create_schematic()
sch.add_schematic_symbol(
    "R1", "Device", "R", (25.4, 25.4),
    value="10k",
)
sch.add_schematic_symbol(
    "C1", "Device", "C", (50.8, 38.1),
    value="100nF",
)
a = sch.get_pin_location("R1", "2")
b = sch.get_pin_location("C1", "1")
sch.add_wire_path([a, (b[0], a[1]), b])
\end{lstlisting}

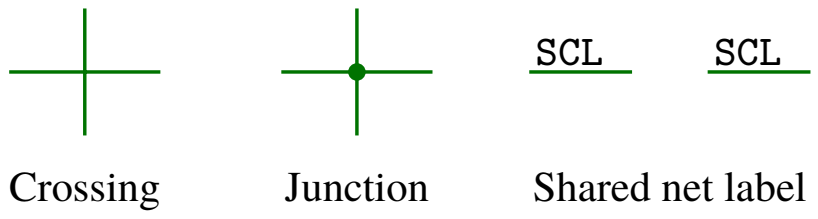
\begin{figure}[t]
  \centering
  \begin{tikzpicture}[x=1cm,y=1cm,
      wire/.style={draw=green!45!black,line width=.65pt},
      every node/.style={font=\footnotesize}]
    \draw[wire] (-.50,0)--(.50,0) (0,-.42)--(0,.42);
    \node[below] at (0,-.54) {Crossing};
    \draw[wire] (1.30,0)--(2.30,0) (1.80,-.42)--(1.80,.42);
    \fill[green!45!black] (1.80,0) circle (1.65pt);
    \node[below] at (1.80,-.54) {Junction};
    \draw[wire] (2.94,0)--(3.62,0) (4.12,0)--(4.80,0);
    \node[above,anchor=south west,inner sep=1pt]
      at (2.94,0) {\texttt{SCL}};
    \node[above,anchor=south west,inner sep=1pt]
      at (4.12,0) {\texttt{SCL}};
    \node[below] at (3.87,-.54) {Shared net label};
  \end{tikzpicture}
  \caption{A bare crossing leaves two nets. A junction and two attached labels with the same in-scope name each join the indicated wires into one net.}
  \label{fig:supp-crossings}
\end{figure}

\noindent The example uses the same API as the benchmark. Figure~\ref{fig:supp-crossings} illustrates how paths and labels specify electrical connections. Section~\ref{sec:supp-prompts} records the prompt templates.

\section{Scoring Details}
\label{sec:supp-scoring}

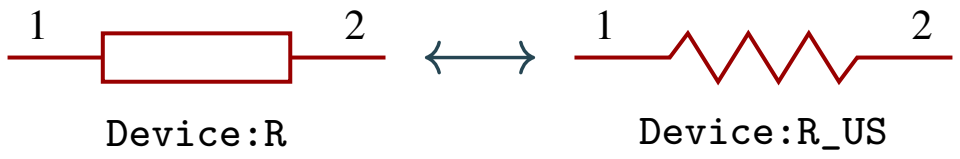
\begin{figure}[t]
  \centering
  \begin{tikzpicture}[x=1cm,y=1cm,
      resistor/.style={draw=red!60!black,line width=.75pt},
      every node/.style={font=\footnotesize}]
    \draw[resistor] (-1.25,0)--(-.62,0) (.62,0)--(1.25,0);
    \draw[resistor] (-.62,-.16) rectangle (.62,.16);
    \node[above] at (-1.05,0) {1};
    \node[above] at (1.05,0) {2};
    \node at (0,-.50) {\texttt{Device:R}};

    \draw[<->,suppblue,line width=.65pt] (1.51,0)--(2.24,0);

    \begin{scope}[xshift=3.75cm]
      \draw[resistor] (-1.25,0)--(-.62,0)--(-.50,.16)--(-.30,-.16)
        --(-.10,.16)--(.10,-.16)--(.30,.16)--(.50,-.16)--(.62,0)--(1.25,0);
      \node[above] at (-1.05,0) {1};
      \node[above] at (1.05,0) {2};
      \node at (0,-.50) {\texttt{Device:R\_US}};
    \end{scope}
  \end{tikzpicture}
  \caption{A verified resistor pair. The registry assigns the rectangular and zigzag symbols to the same resistor class and records both terminals as symmetric.}
  \label{fig:supp-resistor-pair}
\end{figure}

\paragraph{Symbol accuracy.}
We count symbol units actually placed in the saved schematic, including repeated instances and power symbols. We compute a maximum one-to-one match to reference units and report \(M/S\), where \(M\) is the number of matched units and \(S\) is the total number of reference symbols. Matching supports exact library IDs and verified alternatives. The shared symbol registry ties equivalence to the embedded body and pin definitions. Figure~\ref{fig:supp-resistor-pair} shows how a verified rectangular resistor and its zigzag counterpart can match. For netlist alignment, the two resistor terminals remain distinct and may be permuted as a pair.

\paragraph{Valid circuit.}
VC requires successful program execution and a complete \kicad ERC report with zero critical errors. Errors such as conflicting pin drivers, invalid bus connections, and conflicting net names block validity. The standalone-sheet policy retains diagnostics such as undriven power pins, dangling labels, and missing units in the report and excludes them from this decision. This allows a functional block to depend on external circuitry. We evaluate agreement with the reference separately using the exported netlist.

\paragraph{Spatial violation.}
We compare axis-aligned bounding boxes for symbol bodies, electrical labels, and wires. An eligible pair contributes one collision when its intersection exceeds \(0.01\)\,mm along both axes. The evaluator merges adjacent collinear wire segments with the same width and excludes wire--wire pairs. It also exempts a label contacting its anchor wire and a wire ending at a pin when the overlap is confined to the stroke cap. The count \(v_i\) is divided by the reference complexity \(C_i\) for valid outputs to normalize the results. We report the mean over attempted inputs, assigning \(s_i=1\) to failed reconstructions.

\paragraph{Netlist accuracy.}
The evaluator represents each net as a set of terminals and aligns the generated components under one injective mapping to the reference. A legal terminal mapping uses pin numbers and the terminal roles recorded for verified symbol equivalents. Curated passive components permit terminal exchange. Explicit net names and power rails constrain alignment, and unconnected known terminals enter the partition as singleton nets. Each matched pair of nets must agree on all member terminals after alignment. If \(A\) and \(B\) are the reference and generated net counts and \(T\) is the number of matched nets, we compute
\[
  \mathrm{Jaccard}=\frac{T}{A+B-T},\quad
  \mathrm{Precision}=\frac{T}{B},\quad
  \mathrm{Recall}=\frac{T}{A}.
\]
We preserve unavailable or indeterminate verdicts in the artifact records. For the all-input results in the main paper, failed reconstructions receive zero symbol and netlist accuracy and the spatial penalty above.

\paragraph{Worked example.}
The API listing in the example above connects \texttt{R1.2} to \texttt{C1.1}. The other two terminals form singleton nets, yielding three reference nets. Removing that wire splits the joined pair into two singletons, so the output contains four nets. The other two reference nets still match. The resulting scores are Jaccard \(2/(3+4-2)=0.40\), precision \(2/4=0.50\), and recall \(2/3\). Both symbol units remain present. This example isolates the effect of one split net on the netlist accuracy.

\section{Additional Results}
\label{sec:supp-results}

\paragraph{Outcome distribution across models.}
Table~\ref{tab:supp-outcomes} covers all 13 models in the main baseline and the 2,171 inputs in each mode. We classify each model--input outcome at the earliest failed stage. For outputs that pass VC, we use the saved exact-topology verdict. Among the 16,003 retrieval-mode outputs that pass VC, 5,274 (32.96\%) are verified exact matches. Among the 17,022 oracle-mode outputs that pass VC, 9,371 (55.05\%) are verified exact matches. Table~\ref{tab:supp-exact-model} reports exact-match rates by model over all attempted inputs.

\begin{table}[t]
\centering\footnotesize
\setlength{\tabcolsep}{3.5pt}
\caption{Four main recorded baseline outcomes across the 13 models. Percentages for the two VC-pass rows, with nonexact and exact netlist matches, are calculated over the outputs that pass VC in each mode (16,003 retrieval, 17,022 oracle). Percentages for the execution and critical-ERC failure rows are calculated over all 28,223 attempts in each mode.}
\label{tab:supp-outcomes}
\begin{tabular}{@{}lrr@{}}
\toprule
\textbf{Outcome} & \textbf{Retrieval} & \textbf{Oracle}\\
\midrule
Execution failed & 7,412 (26.26\%) & 8,320 (29.48\%)\\
Critical ERC failed & 1,061 (3.76\%) & 1,175 (4.16\%)\\
VC pass, nonexact netlist matches & 10,723 (67.01\%) & 7,628 (44.81\%)\\
VC pass, exact netlist matches & 5,274 (32.96\%) & 9,371 (55.05\%)\\
\bottomrule
\end{tabular}
\end{table}

\begin{table}[t]
\centering\small
\caption{Percentage of the 2,171 inputs for which each model produces a valid circuit with verified \textbf{exact} topology.}
\label{tab:supp-exact-model}
\begin{tabular}{@{}lrr@{}}
\toprule
\textbf{Model} & \textbf{Retrieval} & \textbf{Oracle}\\
\midrule
\modelname{GPT-6-Astra} & 39.9 & 69.9\\
\modelname{GPT-6-Luna} & 11.7 & 26.0\\
\modelname{GPT-6.1-Sol} & 36.8 & 53.8\\
\modelname{GPT-6.1-Terra} & 36.9 & 65.5\\
\modelname{Claude-Opus-5.5} & 19.8 & 32.9\\
\modelname{Claude-Sonnet-5.5} & 9.0 & 13.3\\
\modelname{Claude-Haiku-5.5} & 7.2 & 15.1\\
\modelname{Gemini-4-Argon} & 32.1 & 50.3\\
\modelname{Grok-4.6} & 15.4 & 36.9\\
\modelname{DeepSeek-4.1-Flash} & 15.4 & 29.9\\
\modelname{Gemma-4} & 1.8 & 3.6\\
\modelname{Qwen-3.8-Flash} & 10.3 & 21.7\\
\modelname{Qwen-3.8-27B} & 6.6 & 12.6\\
\bottomrule
\end{tabular}
\end{table}

\paragraph{Symptoms among valid outputs.}
Separately, we flag cases with a missing, additional, or mismatched symbol and cases with at least one spatial collision. These symptoms may co-occur. Symbol mismatches occur in 10,624 of 16,003 retrieval-mode passes (66.4\%) and 3,365 of 17,022 oracle-mode passes (19.8\%). Spatial collisions occur in 9,918 retrieval-mode passes (62.0\%) and 10,796 oracle-mode passes (63.4\%). The two pass sets contain different inputs and model outcomes. Section~\ref{sec:supp-examples} shows examples where a symbol, connectivity, or overlap diagnosis can be traced to the saved schematic.

\onecolumn
\section{Reconstruction Examples Across Complexity Levels}
\label{sec:supp-examples}

We show five input images and the paired retrieval- and oracle-mode artifacts from the archived \modelname{GPT-6-Astra} results at high reasoning effort. The cases cover low, medium, and high complexity. For VC, we apply the current critical-error filter to the saved ERC reports. The gallery includes expanded views of selected regions. Panels are fitted independently to the available space.

\begin{table}[H]
  \centering\small
  \caption{Scores for the cases in Figures~\ref{fig:supp-button}--\ref{fig:supp-micromod}. \(J\) is netlist Jaccard and \(s\) is failure-penalized spatial violation for one sample. SA, \(J\), and \(s\) are on a fractional scale.}
  \label{tab:supp-cases}
  \begin{tabular}{@{}lrcccccccc@{}}
    \toprule
    & & \multicolumn{4}{c}{\textbf{Retrieval}} & \multicolumn{4}{c}{\textbf{Oracle}}\\
    \cmidrule(lr){3-6}\cmidrule(l){7-10}
    \textbf{Reference} & \(C\) & VC & SA & \(J\) & \(s\) & VC & SA & \(J\) & \(s\)\\
    \midrule
    Button circuit & 6 & 1 & .750 & .200 & .000 & 1 & 1.000 & 1.000 & .000\\
    LT3045 regulator & 18 & 1 & 1.000 & 1.000 & .056 & 1 & 1.000 & 1.000 & .056\\
    ESP reset interface & 28 & 1 & 1.000 & 1.000 & .179 & 1 & 1.000 & 1.000 & .000\\
    Connector sheet & 158 & 1 & 1.000 & 1.000 & .146 & 1 & 1.000 & 1.000 & .158\\
    MicroMod full board & 103 & 0 & .000 & .000 & 1.000 & 1 & 1.000 & .870 & .029\\
    \bottomrule
  \end{tabular}
\end{table}

\begin{figure}[H]
  \centering
  \casepanel{Reference input}{%
    \includegraphics[width=\linewidth,height=1.45in,keepaspectratio]{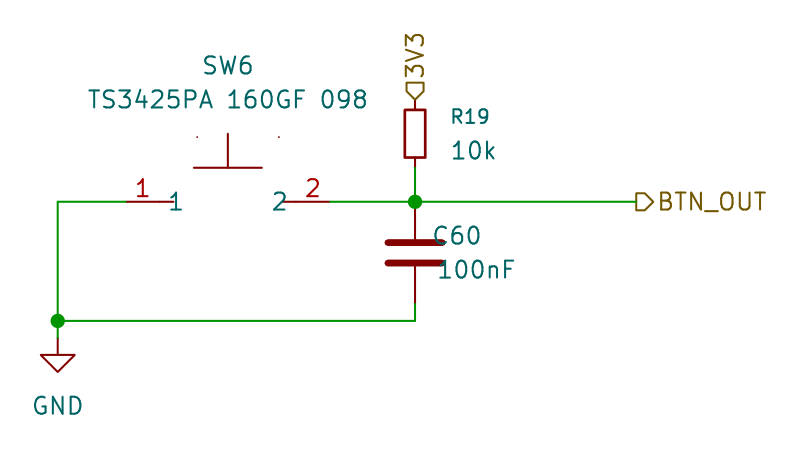}}\hfill
  \casepanel{Retrieval output}{%
    \includegraphics[width=\linewidth,height=1.45in,keepaspectratio]{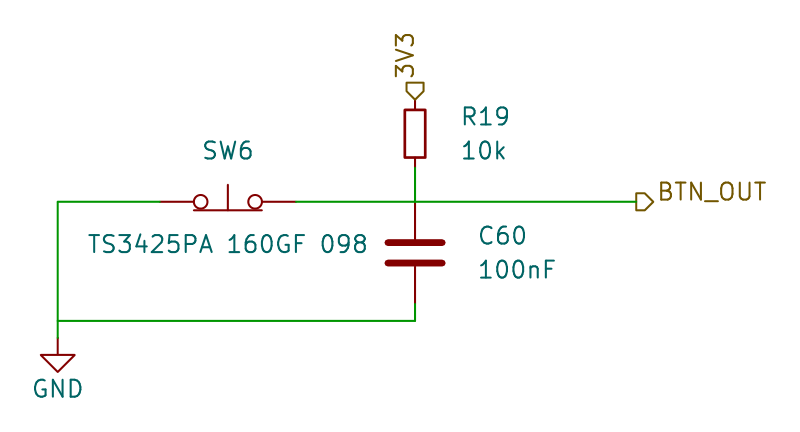}}\hfill
  \casepanel{Oracle output}{%
    \includegraphics[width=\linewidth,height=1.45in,keepaspectratio]{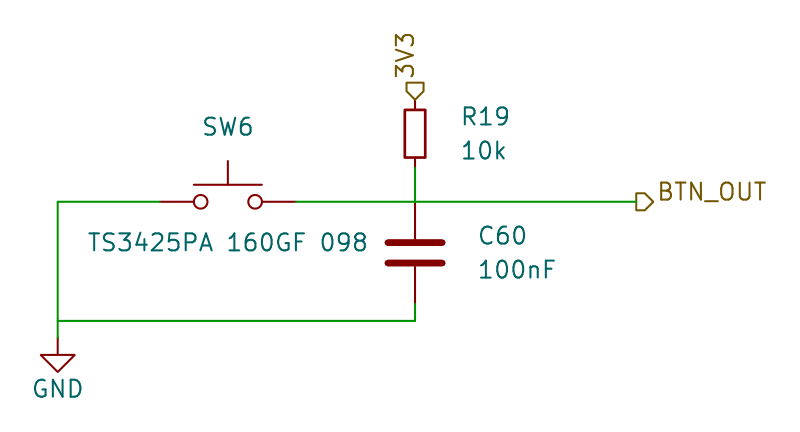}}
  \caption{\textbf{Low complexity (\(C=6\)).} The button circuit has four symbol units and two labels. Retrieval substitutes a push-to-open switch for \texttt{SW6} and matches three symbol units and one of three nets. Oracle uses an equivalent switch and matches all four symbol units and all three nets. Both outputs pass the benchmark ERC check and have zero counted overlaps.}
  \label{fig:supp-button}
\end{figure}

\begin{figure}[H]
  \centering
  \casepanel{Reference input}{%
    \includegraphics[width=\linewidth,height=1.45in,keepaspectratio]{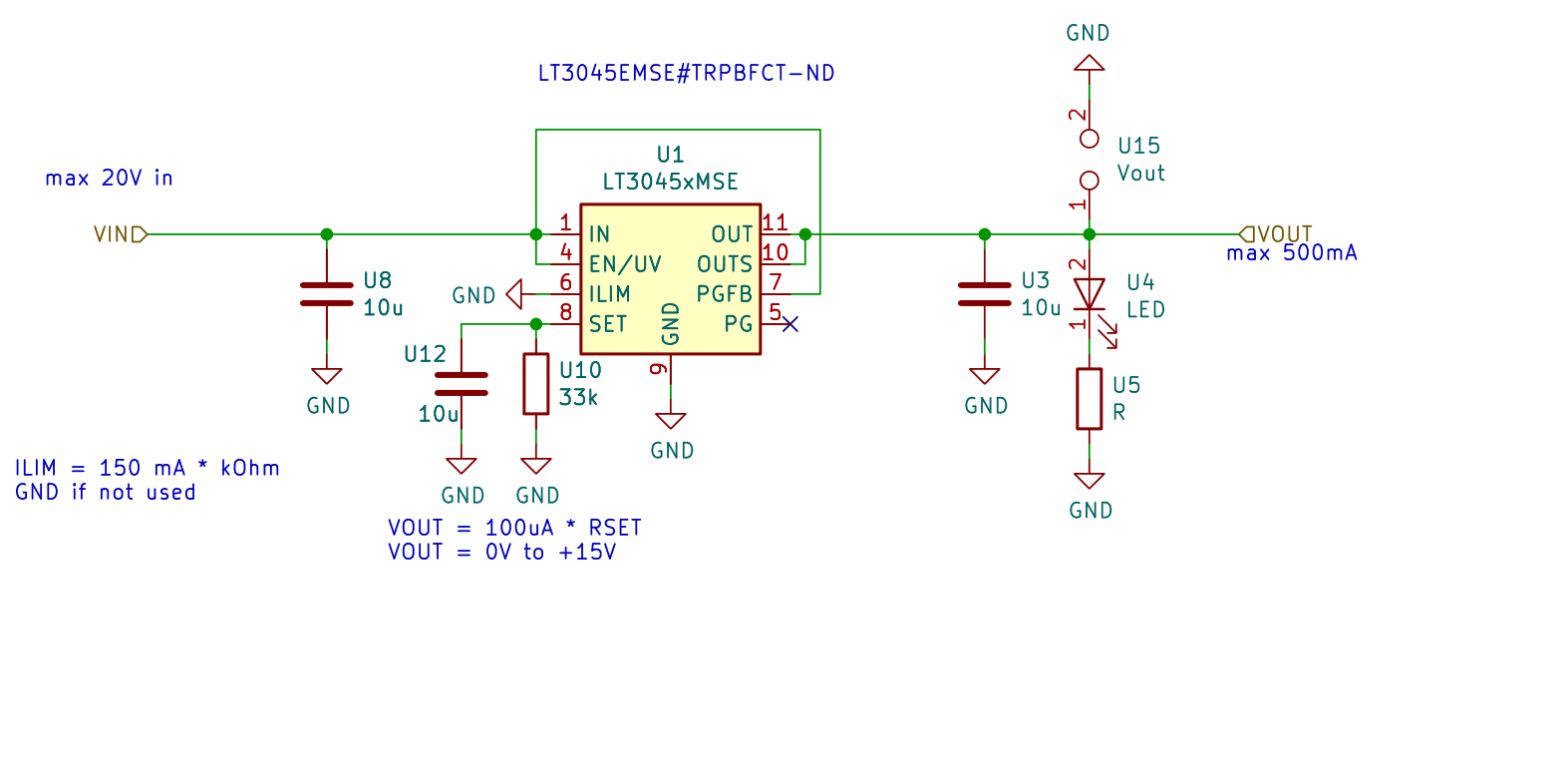}}\hfill
  \casepanel{Retrieval output}{%
    \includegraphics[width=\linewidth,height=1.45in,keepaspectratio]{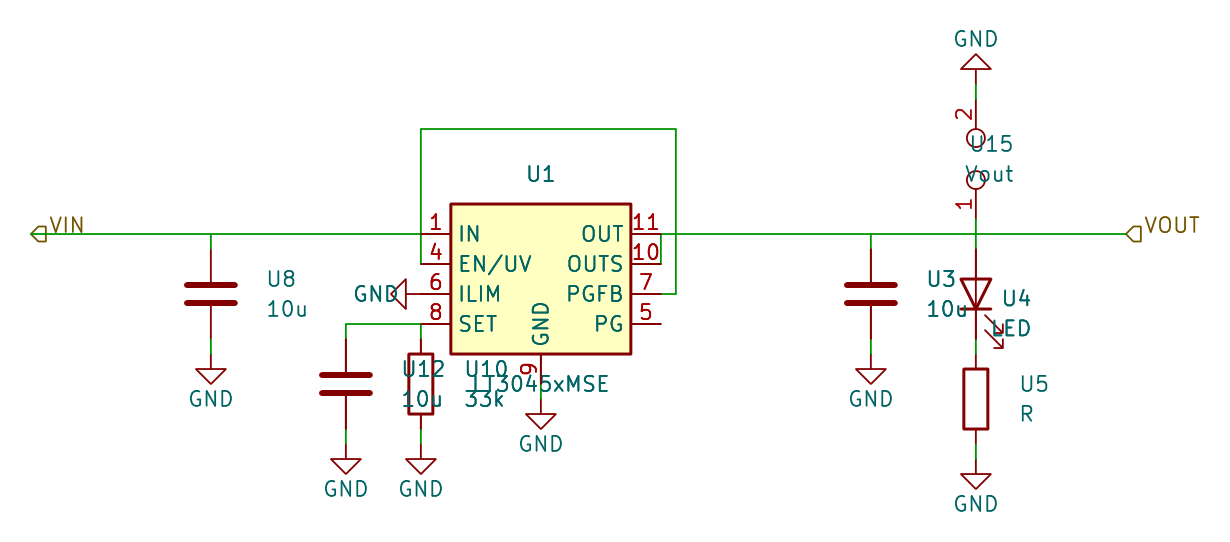}}\hfill
  \casepanel{Oracle output}{%
    \includegraphics[width=\linewidth,height=1.45in,keepaspectratio]{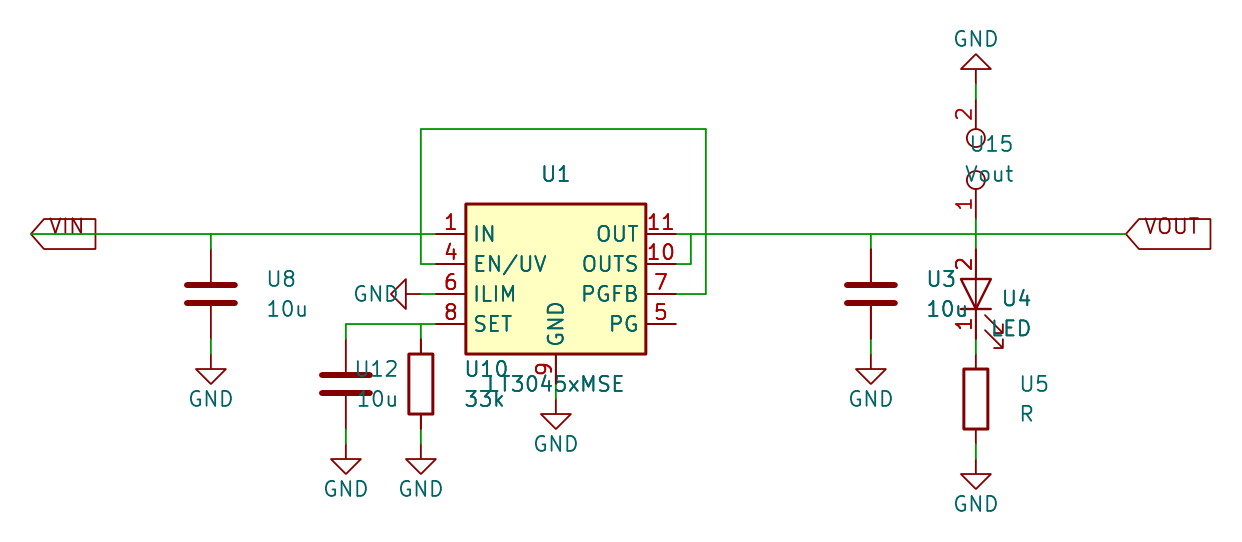}}
  \caption{\textbf{Medium complexity (\(C=18\)).} The LT3045 regulator contains 16 symbol units and two labels. The retrieval output uses equivalent library symbols for the regulator, LED, test point, and GND. Both outputs match all 16 symbol units and all six nets, with one wire--symbol overlap at \texttt{U4} in each output.}
  \label{fig:supp-ldo}
\end{figure}

\clearpage
\begin{figure}[H]
  \centering
  \casepanel{Reference input}{%
    \includegraphics[width=\linewidth,height=1.45in,keepaspectratio]{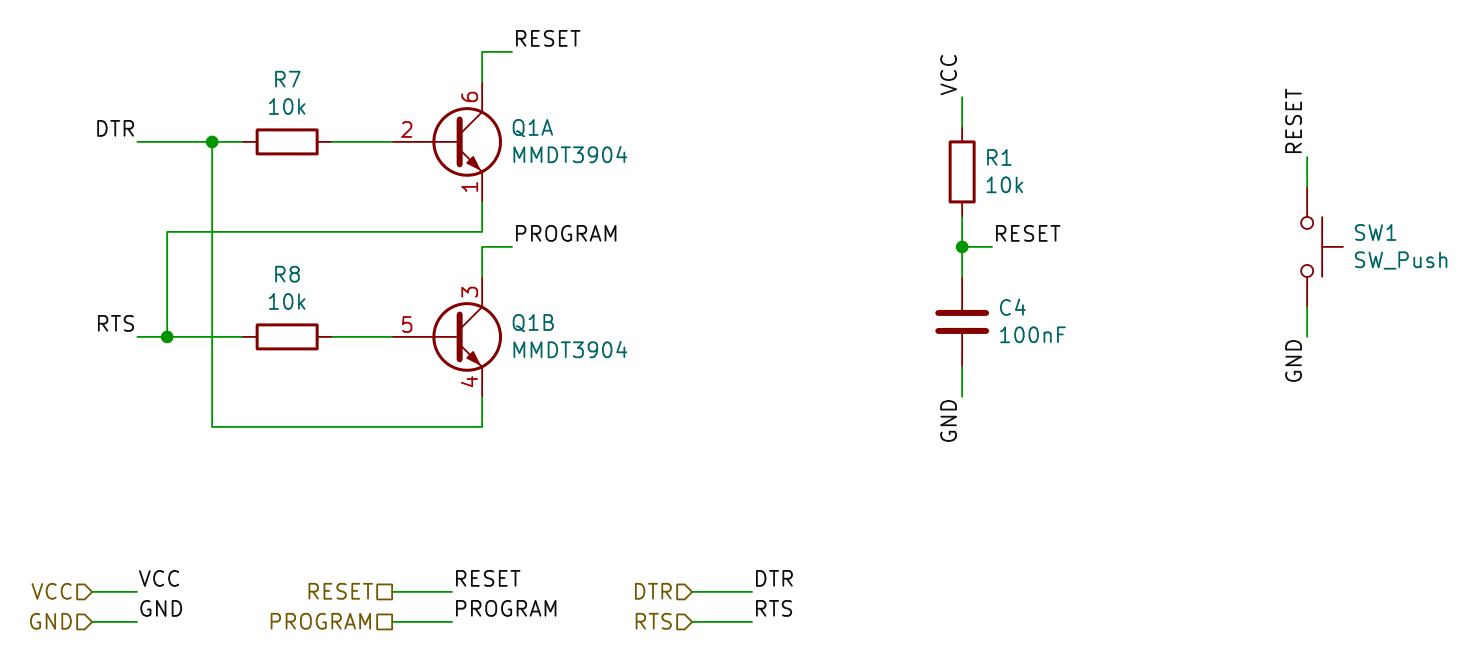}}\hfill
  \casepanel{Retrieval output}{%
    \includegraphics[width=\linewidth,height=1.45in,keepaspectratio]{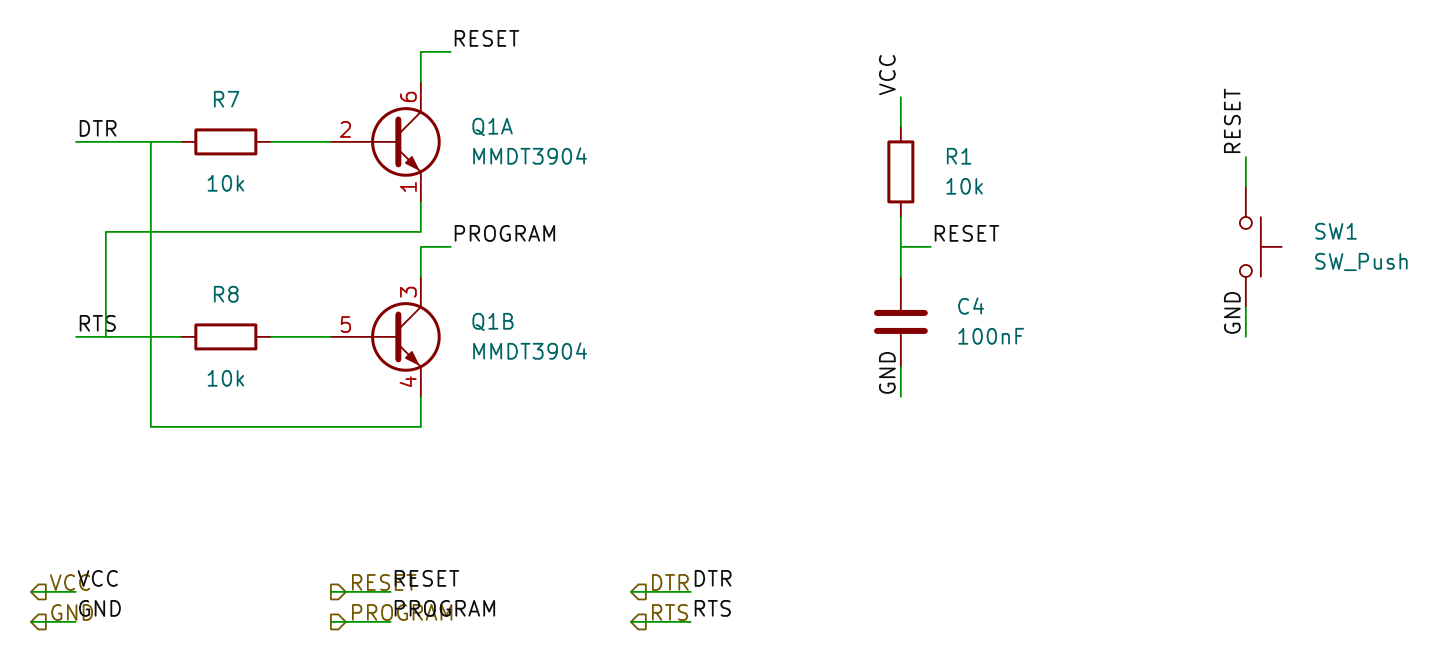}}\hfill
  \casepanel{Oracle output}{%
    \includegraphics[width=\linewidth,height=1.45in,keepaspectratio]{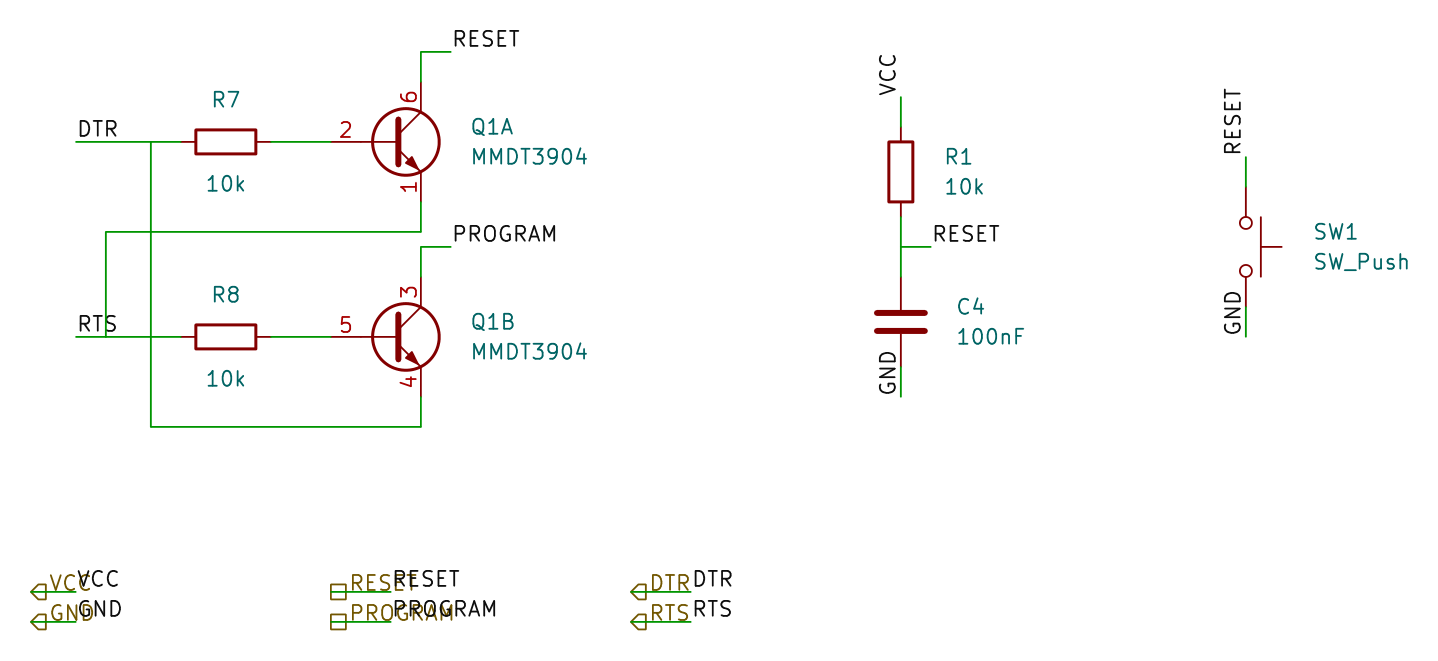}}
  \caption{\textbf{Medium complexity (\(C=28\)).} The ESP reset interface contains seven symbol units and 21 labels. Both outputs match all seven symbol units and all eight nets. Retrieval has five collision pairs, including overlaps between local and hierarchical labels. Oracle has zero counted collisions.}
  \label{fig:supp-reset}
\end{figure}

\begin{figure}[H]
  \centering
  \casepanel{Reference input}{%
    \includegraphics[width=\linewidth,height=1.72in,keepaspectratio]{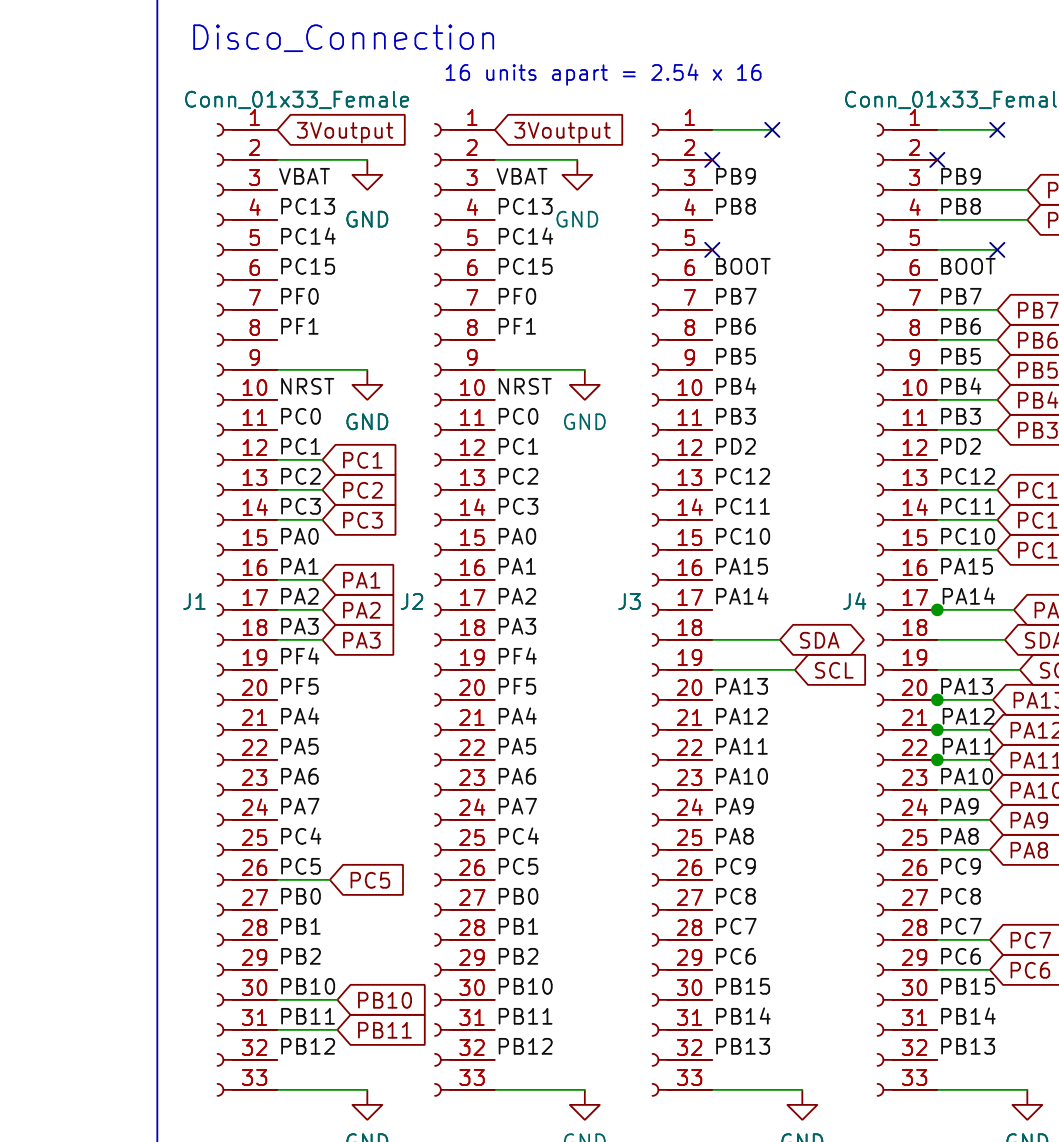}}\hfill
  \casepanel{Retrieval output}{%
    \includegraphics[width=\linewidth,height=1.72in,keepaspectratio]{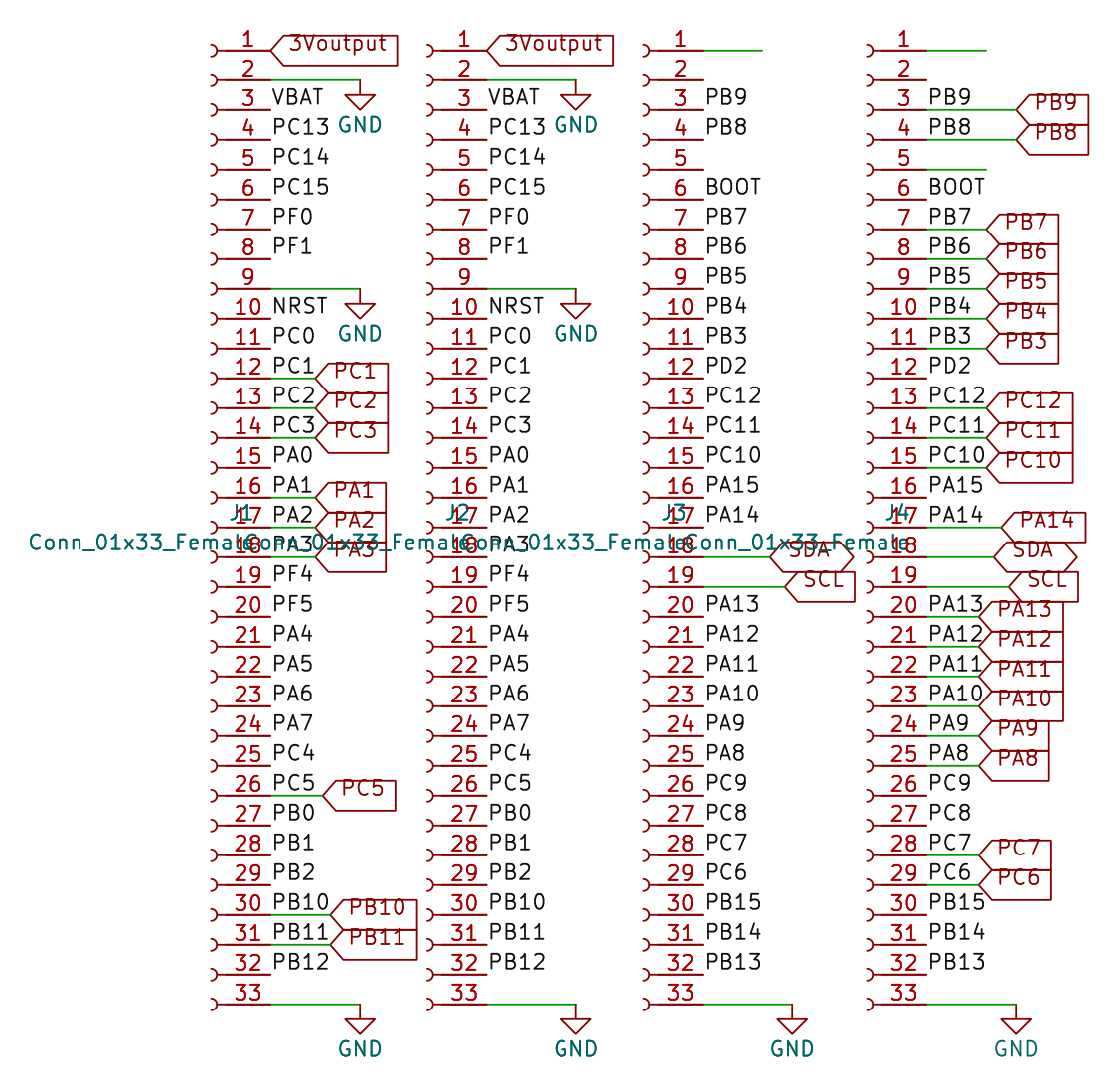}}\hfill
  \casepanel{Oracle output}{%
    \includegraphics[width=\linewidth,height=1.72in,keepaspectratio]{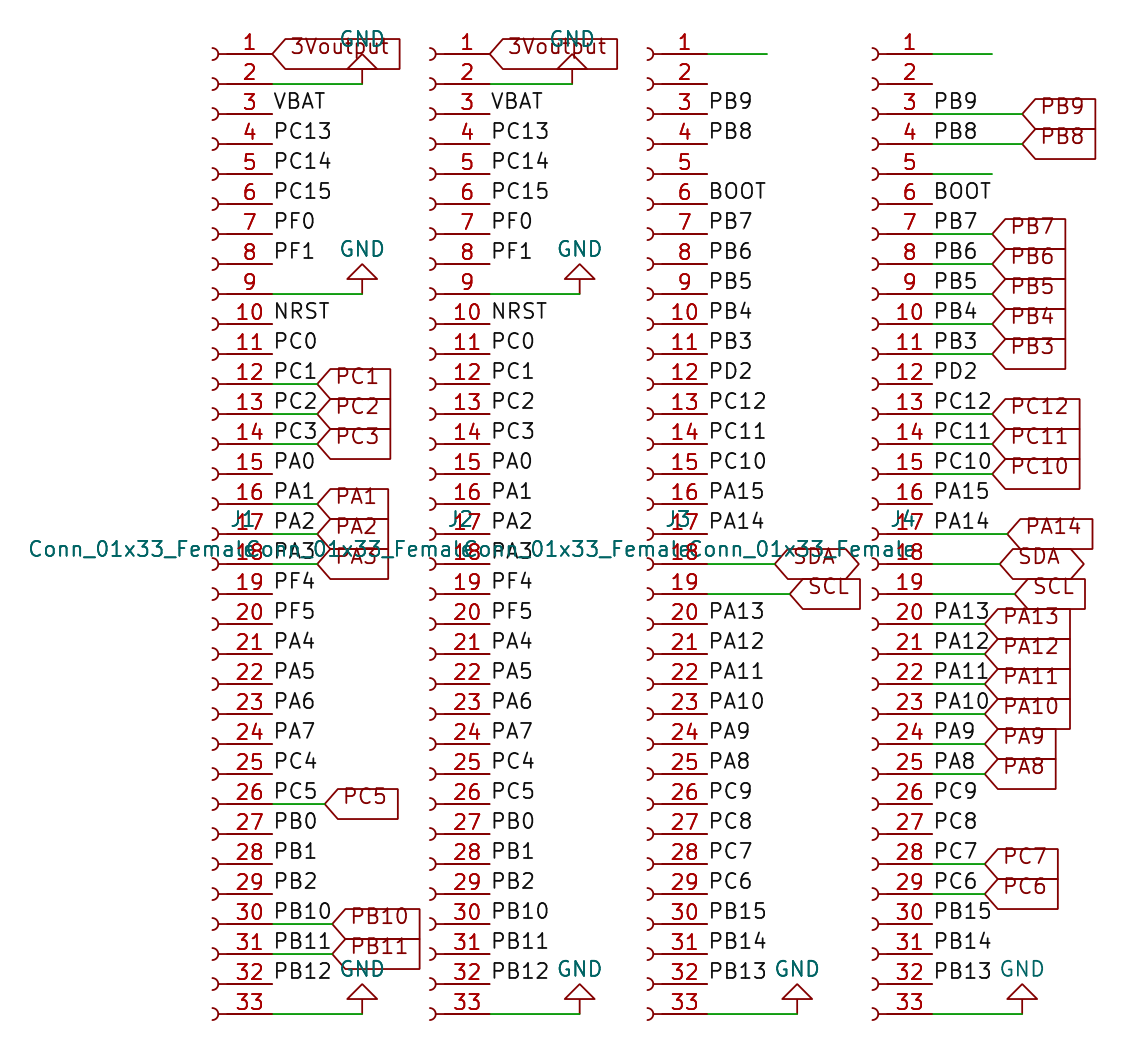}}
  \caption{\textbf{High complexity (\(C=158\)).} The connector sheet has 12 symbol units and 146 labels. Both outputs match all 12 symbol units and all 66 nets. Retrieval uses equivalent GND symbols. The retrieval and oracle outputs contain 23 and 25 collision pairs, respectively. In the oracle output, the \texttt{3Voutput} label overlaps a power symbol near the first connector.}
  \label{fig:supp-connectors}
\end{figure}

\clearpage
\begin{figure}[H]
  \centering
  \casepanel{Reference input}{%
    \includegraphics[width=\linewidth,height=3.12in,keepaspectratio]{images/supplementary/micromod-input.png}}\hfill
  \casepanel{Retrieval partial artifact}{%
    \includegraphics[width=\linewidth,height=3.12in,keepaspectratio]{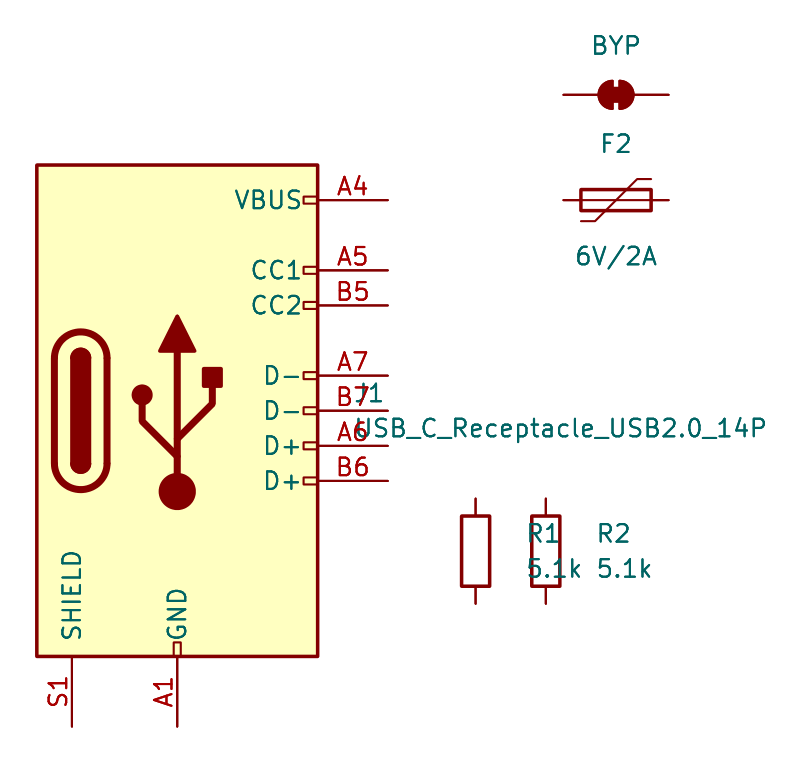}}\hfill
  \casepanel{Oracle output}{%
    \includegraphics[width=\linewidth,height=3.12in,keepaspectratio]{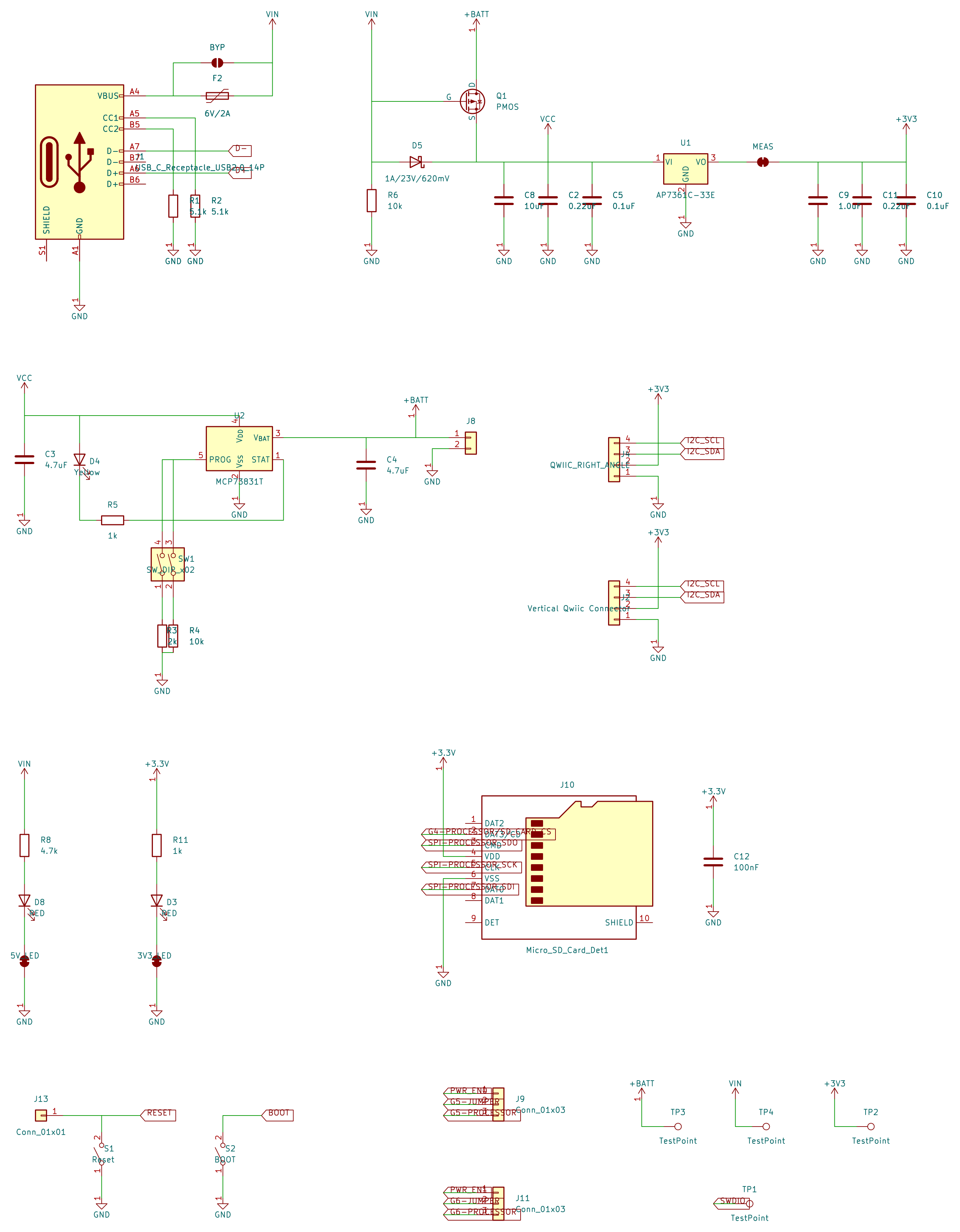}}
  \par\medskip
  \casepanel{Reference USB-C region}{%
    \includegraphics[width=\linewidth,height=1.48in,keepaspectratio]{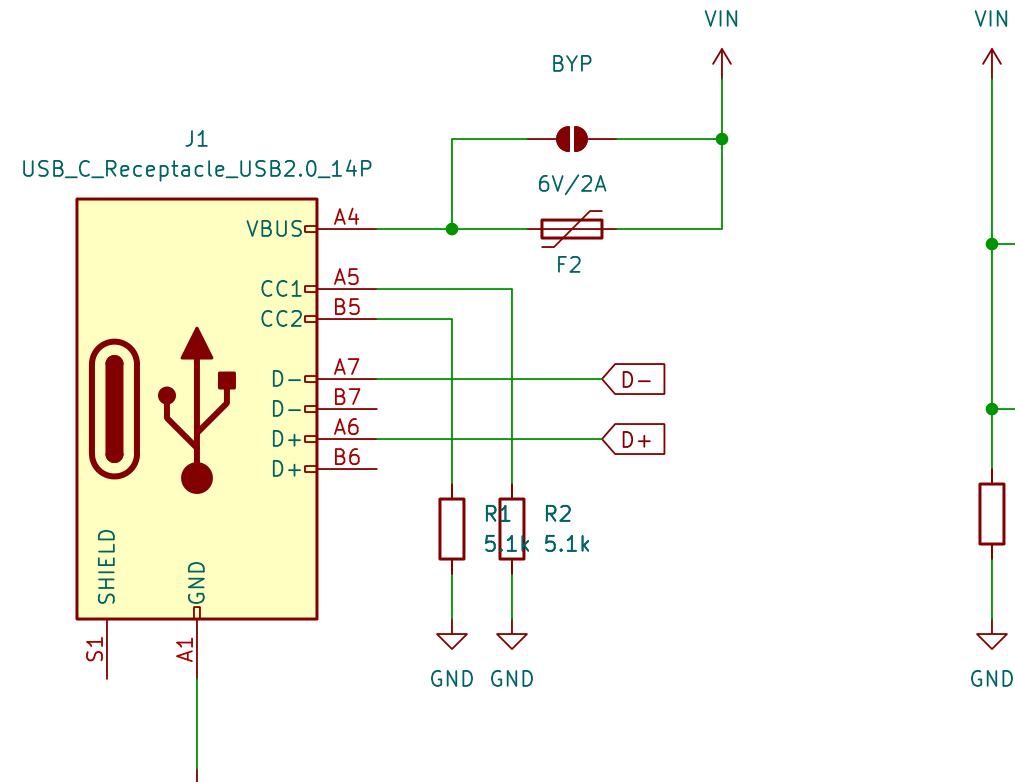}}\hfill
  \begin{minipage}[t]{.319\textwidth}
    \centering\small\textbf{Retrieval execution error}\par\smallskip
    \raggedright
    \texttt{Symbol power:VIN does not exist.}\par\medskip
    The evaluator saved the five placed symbols shown above when execution stopped.
  \end{minipage}\hfill
  \casepanel{Oracle USB-C region}{%
    \includegraphics[width=\linewidth,height=1.48in,keepaspectratio]{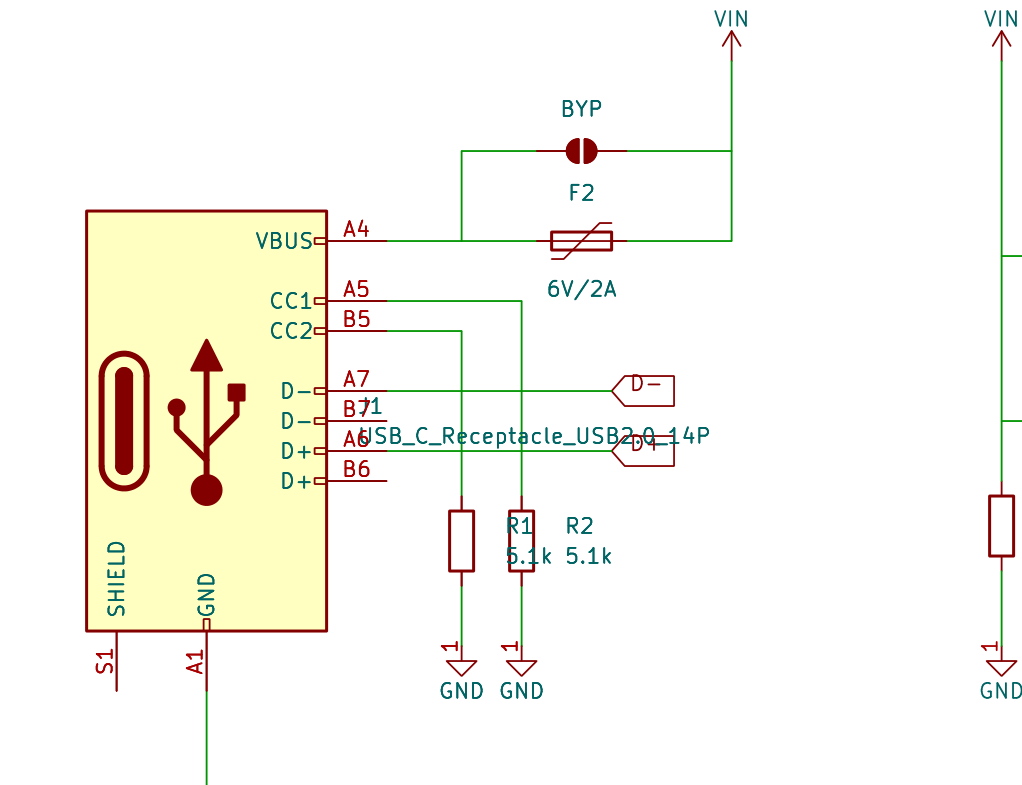}}
  \caption{\textbf{High complexity (\(C=103\)).} The full-board MicroMod sheet has 84 symbol units and 19 labels. Retrieval stops at an unavailable symbol and leaves a partial USB-C block. Oracle passes the benchmark ERC check and matches all 84 symbol units and 40 of 43 reference nets, yielding a netlist Jaccard of \(0.870\). The matched nets include those on either side of the resettable fuse \texttt{F2}, whose terminals are interchangeable.}
  \label{fig:supp-micromod}
\end{figure}

\noindent
The three unmatched oracle nets are the SPI clock and data lines at \texttt{J10.5}, \texttt{J10.7}, and \texttt{J10.3}. The output changes the shared label prefix from \texttt{SPI\_PROCESSOR} to \texttt{SPI-PROCESSOR}.

\twocolumn
\section{Reproducibility}
\label{sec:supp-replay}

We will release the \kicad API, benchmark code and the full dataset with the final paper. The dataset includes the 2,171 reference images, the editable \kicad schematic files, and the exported netlists. The benchmark code includes the prompt templates, the evaluator, and the run inventory with all model outputs and verdicts. The \kicad API is a Python package that provides a programmatic interface to create and manipulate \kicad schematics.

\newpage
\section{Prompt Templates}
\label{sec:supp-prompts}


\subsection{Library selection}
The reference image accompanies this request. The response schema holds the exact selected library names in a list.

\begin{lstlisting}[style=suppprompt]
Find the related schematic libraries for the following user request for a circuit schematic: {sch_request}
{reference image}
###
We have the following components library as listed below:
{library_names in KiCAD catalog}
###
NOTE:
1. Return only exact, case-sensitive library names from the list above in the symbols array, such as "Connector" or "Device". Do not return individual symbol names or Library:Symbol identifiers at this stage.
2. You should include all related libraries, especially the libraries that correspond to the core components in the image which determines its functionality, even for simple components like resistors, capacitors, and inductors, power symbols.
\end{lstlisting}

\subsection{Symbol selection}
The formatted library information lists each candidate's name, library, and description. Every returned symbol supplies a library name and a symbol name.

\begin{lstlisting}[style=suppprompt]
Find the related schematic symbols for the following user request for a circuit schematic: {sch_request}
{image_instruction}
###
We have the following Symbols in different libraries as listed below:
{formatted_lib_info}
###
NOTE:
1. Select only exact library/symbol pairs from the list above. Return each symbol with separate lib_name and name fields, not a Library:Symbol string in either field.
2. You should include all related symbols, even for simple components like resistors, capacitors, and inductors, power symbols.
3. You should specially focus on the libraries that correspond to the core components in the image which determines its functionality, even for simple components like resistors, capacitors, and inductors, power symbols.
4. If you need to add the power symbol of VIN, please use VAA from the library power.
\end{lstlisting}

\subsection{Reconstruction system prompt}
This system prompt accompanies the shared reconstruction request and the netlist-ablation request.

\begin{lstlisting}[style=suppprompt]
Return the complete executable Python program in one ```python code block.
Do not wrap it in JSON or include explanations. Reconstruct the attached schematic using only modules.kicad_sch_api for drawing.
Start with:
    from modules.kicad_sch_api import create_schematic
    sch = create_schematic()
Keep the final schematic in the variable `sch`. The benchmark exports it to the designated output file after execution; do not call export_schematic or write files yourself. Helpers, arithmetic, loops, and standard-library imports are permitted.

Fundamental construction operations:
    sch.add_schematic_symbol(reference, lib_name, sym_name, at,
                             value=None, rotation=0, mirror=None, unit=1)
    sch.get_pin_location(reference, pin_number, unit=1)
    sch.add_wire_path(points)
    sch.add_label(text, at, scope="local", orientation=0, shape="input")

Positions are (x, y) in millimeters, X right and Y down, relative to the symbol library origin. Rotation is 0/90/180/270 counterclockwise on the sheet. Mirror is None, "x" (sheet horizontal axis), or "y" (sheet vertical axis), after rotation. Use exact library/symbol names and exact pin NUMBERS, not pin names. Values are optional and default to sym_name; preserve visible values without inventing them. Symbol-context pin offsets are library coordinates with Y up; obtain placed pin locations through get_pin_location, which applies the sheet transform.

Supply every wire endpoint and bend explicitly. Paths contain at least two points and only horizontal/vertical, nonzero segments. There is no automatic routing or snapping. For example:
    sch.add_schematic_symbol("R1", "Device", "R", (25.4, 25.4), value="10k")
    sch.add_schematic_symbol("C1", "Device", "C", (50.8, 38.1), value="100nF")
    a = sch.get_pin_location("R1", "2")
    b = sch.get_pin_location("C1", "1")
    sch.add_wire_path([a, (b[0], a[1]), b])

Pins, wire endpoints, and label anchors attach to wires. A bare interior crossing stays disconnected; include the crossing as an explicit waypoint in at least one path to join it. Labels attach by their exact anchor coordinates, have scope local/global/hierarchical, and orientation 0/90/180/270. Power symbols are placed with add_schematic_symbol just like other components. Unused pins stay unconnected. Preserve the visible symbols, labels, relative placement, orientations, wire bends, and topology where possible; do not replace visible wires with invented labels or substitute different switches.
\end{lstlisting}

\subsection{Shared reconstruction request}
The reference image and the mode-specific symbol context accompany the request. The generic user request asks for a schematic based on the provided image.

\begin{lstlisting}[style=suppprompt]
The user request is: {sch_request}

We have the following symbols and their related context information as listed below:
{symbol_context}

Generate complete Python code to create this schematic based on the attached reference image. Make sure to:
1. Add all components with correct references and values
2. Connect all pins and labels correctly
3. Use modules.kicad_sch_api, keeping the constructed object in `sch`
4. Draw each wire path explicitly using exact pin numbers and label anchors
5. Preserve the visible symbol types, labels, orientations, and relative layout;
   avoid collisions without imposing an arbitrary minimum component spacing
6. The benchmark exports `sch`; do not write schematic files yourself
\end{lstlisting}

\newpage
\subsection{Ground-truth netlist request}
This condition adds the compact netlist directly exported from the ground-truth schematic. Each net lists its reference designator and pin number pairs.

\begin{lstlisting}[style=suppprompt]
The user request is: {sch_request}

We have the following symbols and their related context information as listed below:
{symbol_context}

The ground-truth netlist below is the AUTHORITATIVE electrical connectivity of the target schematic. Each net lists the component pins (ref.pin) that must be electrically connected together (a pin's function is shown in parentheses when available):
{netlist_spec}

Generate complete Python code to create this schematic based on the attached reference image AND the ground-truth netlist above. Make sure to:
1. Add all components with correct references and values (match the netlist components exactly)
2. Reproduce EVERY net in the ground-truth netlist: connect exactly the pins listed for each net, and do not add or drop connections
3. Use the reference image only for component placement/layout; use the netlist as the source of truth for connectivity
4. Use modules.kicad_sch_api with exact pin numbers and explicit wire paths
5. Preserve the visible symbols, labels, orientations, and relative layout;
   avoid collisions without imposing an arbitrary minimum component spacing
6. Keep the constructed object in `sch`; the benchmark exports it automatically
\end{lstlisting}

\paragraph{Example of the netlist field.}
For the resistor and capacitor in Section~\ref{sec:supp-scoring}, the formatter produces the following payload from the \kicad netlist. It retains the two unconnected terminals as singleton records.

\begin{lstlisting}[style=supptext]
Components:
  C1: Device:C (value=100nF)
  R1: Device:R (value=10k)
Nets:
  Net-(C1-Pad1): C1.1, R1.2
  unconnected-(C1-Pad2): C1.2
  unconnected-(R1-Pad1): R1.1
\end{lstlisting}

\end{document}